\documentclass{article}

\usepackage[final,main]{neurips_2026}

\usepackage[utf8]{inputenc} 
\usepackage[T1]{fontenc}    
\usepackage{url}            
\usepackage{booktabs}       
\usepackage{array}          
\usepackage{amsfonts}       
\usepackage{nicefrac}       
\usepackage{microtype}      
\usepackage[table]{xcolor}
\usepackage{amsmath}
\usepackage[hidelinks]{hyperref}

\usepackage{graphicx}
\usepackage{color}
\usepackage{mathrsfs}
\usepackage{ragged2e}
\usepackage{multirow}
\usepackage{multicol}
\usepackage{amssymb}
\usepackage{listings}
\usepackage{subcaption}

\definecolor{dkgreen}{rgb}{0,0.6,0}
\definecolor{gray}{rgb}{0.55,0.55,0.55}
\definecolor{mauve}{rgb}{0.58,0,0.82}
\definecolor{citecolor}{HTML}{0071bc}

\definecolor{basegaincolor}{RGB}{0,120,90}
\definecolor{oursgaincolor}{RGB}{170,50,50}
\definecolor{oursrow}{RGB}{245,228,228}

\definecolor{basegaincolor}{RGB}{70,130,90}    
\definecolor{oursgaincolor}{RGB}{180,70,70}    
\definecolor{othergaincolor}{RGB}{70,105,160}  

\newcommand{\ggain}[1]{\textcolor{basegaincolor}{\scriptsize(#1)}}
\newcommand{\ogain}[1]{\textcolor{oursgaincolor}{\scriptsize(#1)}}
\newcommand{\bgain}[1]{\textcolor{othergaincolor}{\scriptsize(#1)}}

\newif\ifshowrevisions
\showrevisionstrue
\DeclareRobustCommand{\rev}[1]{\ifshowrevisions\textcolor{black}{#1}\else#1\fi}
\newenvironment{revision}{%
  \ifshowrevisions\color{black}\captionsetup{font={color=black}}\fi
}{\par}

\title{Beyond Pixel-wise Supervision: Local Structure Regularization for Semantic Segmentation}

\author{%
  \rev{\normalfont\mdseries Wei Huang$^{1,2}$ \qquad Chenying Liu$^{1,2}$ \qquad Yilei Shi$^{1}$} \\
  \rev{\normalfont\mdseries Zhitong Xiong$^{1}$ \qquad Xiao Xiang Zhu$^{1,2}$} \\
  \rev{$^{1}$Chair of Data Science in Earth Observation} \\
  \rev{Technical University of Munich, 80333 Munich, Germany} \\
  \rev{$^{2}$Munich Center for Machine Learning, 80333 Munich, Germany} \\
  \rev{{\small\texttt{\{w2wei.huang, chenying.liu, yilei.shi,}}} \\
  \rev{{\small\texttt{zhitong.xiong, xiaoxiang.zhu\}@tum.de}}}
}

\begin{document}

\maketitle

\begin{abstract}
Visual foundation models (VFMs) provide strong region-level representations for semantic segmentation, substantially improving high-level semantic understanding. However, accurate boundary recovery remains challenging, especially for fine structures and semantic transitions. A key reason is that conventional pixel-level supervision largely treats pixels independently and lacks explicit modeling of local structure and neighboring-pixel relationships. 
To address this issue, we propose a \textbf{Local Structure} (LS) regularization framework that constrains the second-order local organization of semantic transition regions. Unlike existing boundary losses that mainly supervise contour location, distance, overlap, or topology, LS models boundary neighborhoods through a structure-tensor representation of semantic probability fields. It decomposes local boundary structure into two complementary cues: \textbf{Local Structure Magnitude} (LSM), which measures the strength of anisotropic class transitions, and \textbf{Local Structure Orientation} (LSO), which describes their dominant geometric orientation.
LS is model-agnostic, compatible with different VFM-backbone--decoder combinations, and introduces no extra inference cost. Extensive experiments on four diverse datasets show that LS consistently improves boundary-sensitive performance while also enhancing overall IoU, demonstrating its effectiveness for boundary-structure learning in semantic segmentation. The code of LS is at \url{https://github.com/zhu-xlab/Local-Structure-Regularization}.
\end{abstract}    
\section{Introduction}

Semantic segmentation aims to assign a semantic category to each pixel in an image. Recently, large-scale pretrained visual foundation models (VFMs), especially ViT-based ones \citep{Oquab2024DINOv2,Strudel2021Segmenter,Xie2021SegFormer,Cheng2022Mask2Former}, have shown strong performance in semantic segmentation. With rich pretrained priors and transferable representations, these models provide powerful region- and object-level semantic understanding. Consequently, in many downstream segmentation tasks, high-level semantic modeling is no longer the main bottleneck during fine-tuning.

As region-level semantic understanding becomes increasingly reliable, further performance improvement depends more on semantic boundary quality, yet accurate recovery of fine structures remains challenging. Although boundary pixels occupy only a small fraction of an image and are often under-emphasized by standard region-overlap metrics such as overall Intersection over Union (IoU), they play a disproportionately important role in visual quality and boundary-aware evaluation \citep{Cheng2021BoundaryIoU,Takikawa2019GatedSCNN}. Moreover, semantic boundaries not only determine contour localization accuracy, but also affect the local structure consistency of class-transition regions.

Existing semantic segmentation methods still mainly rely on pixel-wise supervision, such as cross-entropy (CE). These losses are effective for semantic discrimination, but they supervise pixels individually and provide limited constraints on how neighboring pixels are organized. In contrast, semantic boundaries are local transition structures whose quality depends on both accurate contour localization and coherent neighborhood geometry. Boundary-aware losses further improve contour localization through diverse forms of supervision, including boundary alignment, distance consistency, overlap-based optimization, and topology preservation. However, most of them impose constraints on boundary pixels or regions, rather than explicitly modeling the local structure of semantic transitions, such as boundary response strength and dominant orientation. This limitation becomes more important in VFM-based segmentation, where strong region-level semantics have already been learned and further improvement increasingly relies on preserving fine local structures.

\begin{figure}[h]
    \centering
    \includegraphics[width=1.0\linewidth]{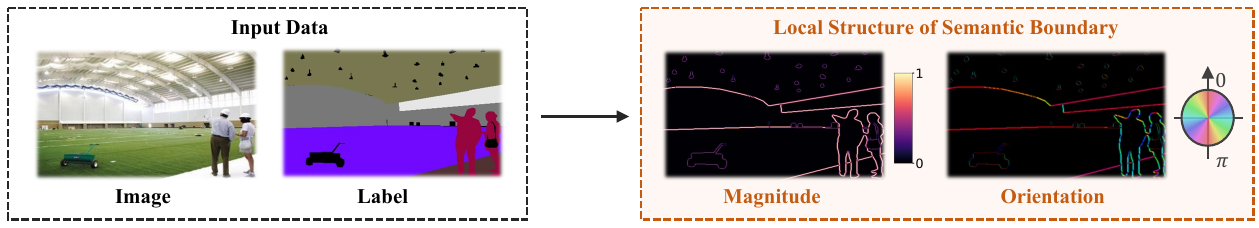}
    \caption{Overview of the proposed LS regularization, which models semantic boundary structure with LSM and LSO and enforces prediction-target consistency within boundary-buffer regions.}
    \label{fig:motivation}
\end{figure}

To address this issue, we move beyond pixel-wise supervision and explicitly model the \textbf{Local Structure} (LS) around semantic boundaries. LS characterizes local semantic transitions from two complementary aspects: transition strength and dominant orientation. This formulation leads to two cues defined in this work, namely \textbf{Local Structure Magnitude} (LSM) and \textbf{Local Structure Orientation} (LSO), as shown in Fig.~\ref{fig:motivation}. LSM captures the strength of local anisotropic transitions, while LSO describes their geometric orientation. Although inspired by the classical structure tensor, LS adapts and extends it into a differentiable and trainable regularization objective on semantic probability fields, enabling LSM and LSO to supervise deep segmentation models end-to-end.

Building on this formulation, we propose LS regularization for semantic segmentation. Rather than replacing conventional pixel-wise supervision, LS augments it with an auxiliary loss imposed on semantic boundary-buffer regions. By jointly regularizing LSM and LSO, LS encourages predictions to preserve not only semantic correctness, but also coherent local boundary structures.

Extensive experiments on three generic computer vision datasets, including ADE20K, COCO, and Cityscapes, and a remote sensing semantic segmentation dataset, ISPRS-Potsdam, demonstrate that the proposed method consistently improves boundary quality while maintaining or even improving overall IoU. Moreover, LS introduces only small training-time overhead, incurs no extra inference complexity, and can be readily integrated with different VFM backbones and segmentation decoders, making it a practical plug-in enhancement for semantic segmentation.

Our main contributions are threefold:
\begin{itemize}
    \item We revisit a remaining limitation of VFM-based semantic segmentation: although pretrained VFMs provide strong region-level semantics, they do not necessarily ensure coherent local boundary structures in dense predictions.

    \item We adapt and extend classical structure-tensor analysis from scalar image fields to multi-channel semantic probability fields. Based on this formulation, we derive two complementary cues, \textbf{Local Structure Magnitude} (LSM) and \textbf{Local Structure Orientation} (LSO), to characterize the strength and orientation of semantic transitions.

    \item We develop a class-aware and boundary-buffer-weighted \textbf{LS} regularization loss that enables LSM and LSO to provide end-to-end supervision for local boundary-structure learning. The proposed loss is model-agnostic, introduces no inference overhead, and consistently improves both boundary-sensitive and overall segmentation performance.
\end{itemize}
\vspace{-0.1cm}
\section{Related Work}
\vspace{-0.1cm}

\subsection{Semantic segmentation with visual foundation models}

Recent semantic segmentation systems increasingly build on large-scale pretrained ViT-based visual backbones. Earlier representative models include ViT itself~\citep{Dosovitskiy2021ViT} and masked-pretraining variants such as MAE~\citep{He2022MAE}, while more recent visual foundation models (VFMs), such as DINOv2~\citep{Oquab2024DINOv2}, DINOv3~\citep{Simeoni2025DINOv3}, and RADIOv2.5~\citep{Heinrich2025RADIOv25}, further improve the quality and transferability of visual representations through large-scale self-supervised pretraining. These backbones provide strong patch- and object-level semantic features, making them increasingly attractive for semantic segmentation.

To adapt such backbones to dense prediction, existing methods typically combine them with different prediction heads or decoders, ranging from simple linear heads to stronger dense prediction modules such as UPerNet~\citep{Xiao2018UPerNet} and DPT~\citep{Ranftl2021DPT}. In addition, ViT-Adapter explicitly introduces dense-prediction inductive bias to better transfer plain ViT features to segmentation and related dense prediction tasks~\citep{Chen2023ViTAdapter}. In practice, these backbone--decoder or adapter combinations constitute the dominant technical route of VFM-based segmentation models. Related studies in remote sensing explore multiscale cross-domain fusion for joint hyperspectral and LiDAR classification~\citep{song2025mcfnet} and robust image--text retrieval under noisy correspondence~\citep{song2026robust}.

This paradigm provides a solid foundation for semantic segmentation, with strong region-level semantics and transferability. However, strong semantic representations do not automatically guarantee coherent local boundary structures in dense predictions. Therefore, further improvement still requires explicit regularization of local boundary organization.

\subsection{Boundary-aware and structure-aware supervision}

The dominant supervision for semantic segmentation remains pixel-wise or region-based losses, such as CE, Dice, and IoU-oriented objectives \citep{Berman2018Lovasz}. These losses mainly optimize per-pixel category assignment or region overlap, but provide limited constraints on how neighboring pixels should be structurally organized around semantic boundaries.

To move beyond isolated pixel classification, many works introduce explicit boundary-aware or structure-aware supervision. Representative examples include Gated-SCNN~\citep{Takikawa2019GatedSCNN}, which enhances boundary localization through a dedicated shape stream, Active Boundary Loss~\citep{Wang2022ABL}, which encourages boundary alignment, Boundary Loss~\citep{Kervadec2021BoundaryLoss}, which emphasizes contour consistency from a distance-based perspective, and clDice~\citep{Shit2021clDice}, which improves topological preservation by constraining soft centerline overlap. More recent studies also explore boundary-enhanced feature bridging~\citep{an2025deep} and topology-preserving persistent feature matching~\citep{wen2025topology}.

These methods enhance boundary-aware supervision from different perspectives, but their objectives differ from the proposed LS regularization. Boundary Loss and distance-map losses encode contour distance, ABL focuses on boundary alignment, clDice emphasizes topological connectivity, and Boundary DoU optimizes boundary-region overlap. In contrast, LS explicitly models second-order structural relationships among neighboring pixels in semantic transition regions. By jointly constraining anisotropic magnitude and dominant orientation through differentiable structure-tensor analysis, LS provides a complementary geometric prior beyond contour-distance, alignment-, overlap-, or topology-oriented supervision.
\section{Local Structure Regularization for Semantic Segmentation}

\begin{figure}[h]
    \centering
    \includegraphics[width=1.0\linewidth]{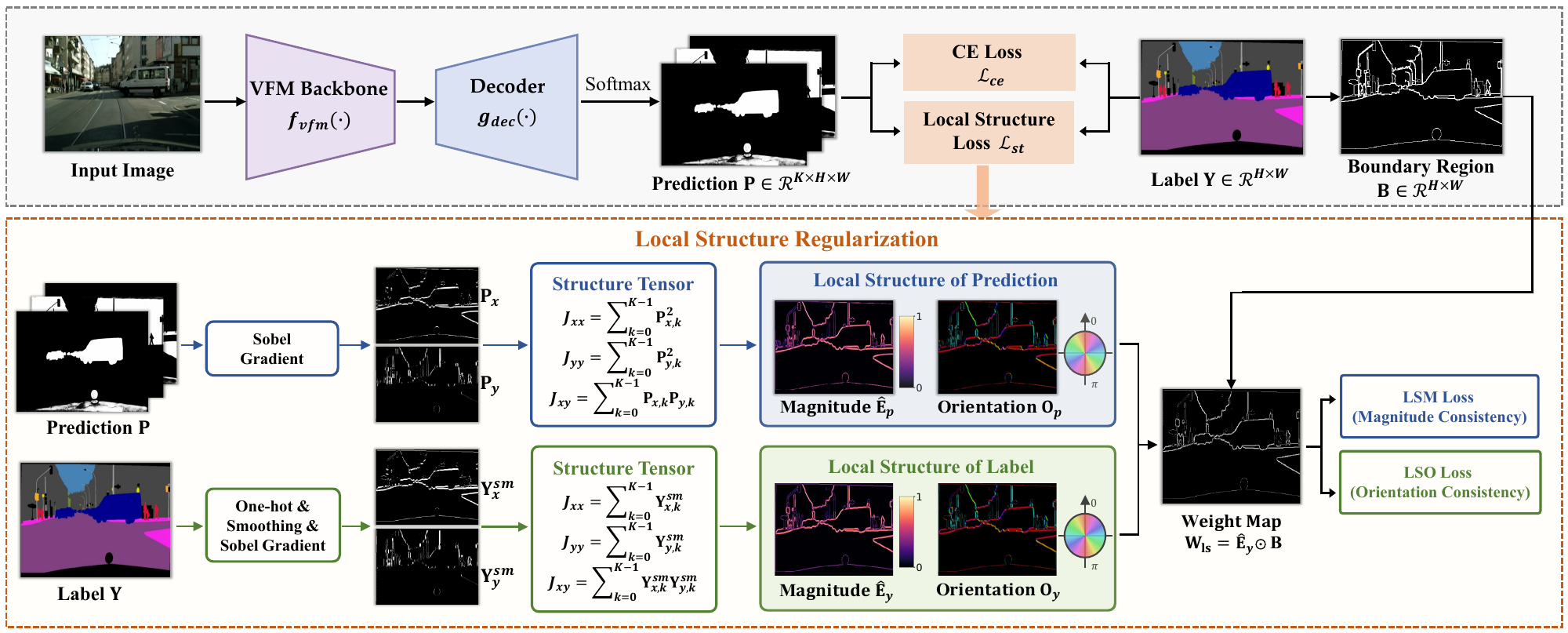}
    \caption{Overview of the proposed LS regularization. Given the prediction and target label maps, LS constructs a boundary-buffer region and computes structure-tensor-based LSM and LSO representations for both branches. It then enforces magnitude and orientation consistency within the boundary-buffer region to regularize local semantic-transition structures.}
    \label{fig:method_ls}
\end{figure}

This section presents the proposed Local Structure (LS) regularization, as illustrated in Fig.~\ref{fig:method_ls}. We first introduce the generic VFM-based semantic segmentation framework, then construct a boundary-buffer region to localize semantic transitions. Based on this region, we model semantic boundary structure using a structure-tensor-based representation, which consists of Local Structure Magnitude (LSM) and Local Structure Orientation (LSO). Finally, we formulate the LS consistency loss and integrate it into the overall training objective.

\subsection{Segmentation prediction generation}

Our method is built on a generic VFM-based semantic segmentation framework. Given an input RGB image $\mathbf{X}\in\mathbb{R}^{3\times H\times W}$, we feed it into a VFM backbone and a segmentation decoder to obtain the prediction probability map:
\begin{equation}
\mathbf{P}
=
\mathrm{Softmax}\!\left(g_{\mathrm{dec}}\!\left(f_{\mathrm{vfm}}(\mathbf{X})\right)\right),
\qquad
\mathbf{P}\in[0,1]^{K\times H\times W},
\label{eq:prob_map}
\end{equation}
where $f_{\mathrm{vfm}}(\cdot)$ and $g_{\mathrm{dec}}(\cdot)$ denote the VFM backbone and the segmentation decoder, respectively, and $K$ is the number of semantic classes. The proposed LS regularization is imposed on the output probability field $\mathbf{P}$, and therefore does not depend on a specific backbone or decoder architecture.

\subsection{Boundary-buffer region construction}

Semantic boundaries are not isolated pixels but local transition regions where neighboring pixels jointly form structured class changes. Therefore, instead of applying LS regularization over the entire image, we first construct a boundary-buffer mask from the target label map.

Given a label map $\mathbf{Y}\in\{0,1,\dots,K-1\}^{H\times W}$, we convert it into a $K$-channel one-hot map 
$\mathbf{Y}^{\mathrm{oh}}\in\{0,1\}^{K\times H\times W}$.
Based on $\mathbf{Y}^{\mathrm{oh}}$, we identify semantic transition regions by checking whether a local neighborhood contains both foreground and background responses for each class. Specifically, the boundary-buffer mask is defined as
\begin{equation}
\mathbf{B}
=
\max_{k\in\{0,\dots,K-1\}}
\left[
\mathbb{I}
\Big(
\mathrm{MaxPool}_{k_b}(\mathbf{Y}^{\mathrm{oh}}_k)
-
\mathrm{MinPool}_{k_b}(\mathbf{Y}^{\mathrm{oh}}_k)
>0
\Big)
\right],
\label{eq:boundary_buffer_mask}
\end{equation}
where $\mathbf{B}\in\{0,1\}^{H\times W}$ denotes the binary boundary-buffer mask, $k_b$ is the neighborhood size, and $\mathbb{I}(\cdot)$ is the indicator function.

Since each channel of $\mathbf{Y}^{\mathrm{oh}}$ is binary-valued, the term
\begin{equation}
\mathrm{MaxPool}_{k_b}(\mathbf{Y}^{\mathrm{oh}}_k)
-
\mathrm{MinPool}_{k_b}(\mathbf{Y}^{\mathrm{oh}}_k)
\label{eq:local_label_variation}
\end{equation}
is positive only when a class transition exists within the local neighborhood. Therefore, $\mathbf{B}$ forms a boundary-buffer band rather than a one-pixel contour. This design is suitable for local structure modeling, because both boundary magnitude and orientation are defined over a local neighborhood. Ignored pixels are further excluded from the supervision region using a valid mask.

\subsection{Structure-tensor-based LS representation}
Given the boundary-buffer region, local boundary structure is modeled for both the prediction and target branches. Specifically, the classical structure tensor is adapted from scalar image fields to multi-channel semantic probability fields for differentiable boundary-structure regularization, with additional background provided in Appendix~\ref{app:structure_tensor_background}. The prediction branch directly uses the probability map $\mathbf{P}$, while the target branch uses a channel-wise smoothed one-hot label map:
\begin{equation}
\mathbf{Y}^{\mathrm{sm}}
=
G_{\mathrm{avg}}^{\,k_s}
*
\mathbf{Y}^{\mathrm{oh}},
\label{eq:smoothed_target}
\end{equation}
where $k_s$ is the smoothing kernel size. This step suppresses local label noise and zigzag artifacts around semantic boundaries, providing a more stable target field for subsequent LS estimation.

To unify the formulation, let $\mathbf{U}\in\mathbb{R}^{K\times H\times W}$ denote a generic multi-channel field, which can be either the prediction probability map $\mathbf{P}$ or the smoothed target map $\mathbf{Y}^{\mathrm{sm}}$. We first compute channel-wise spatial gradients using Sobel operators:
\begin{equation}
\mathbf{U}_x = S_x * \mathbf{U},
\qquad
\mathbf{U}_y = S_y * \mathbf{U},
\label{eq:sobel_gradients}
\end{equation}
where $S_x$ and $S_y$ denote the horizontal and vertical Sobel kernels, respectively. Specifically, for each semantic channel $k$, the gradients are computed as
\begin{equation}
U_{x,k}=S_x * U_k,
\qquad
U_{y,k}=S_y * U_k,
\qquad k\in\{0,\dots,K-1\}.
\label{eq:sobel_channelwise}
\end{equation}
These gradients provide first-order local variation cues of the semantic probability or target field.

Based on these gradients, we construct the local structure tensor components as
\begin{equation}
J_{xx}(\mathbf{U})
=
\sum_{k=0}^{K-1} U_{x,k}^{2},
\qquad
J_{yy}(\mathbf{U})
=
\sum_{k=0}^{K-1} U_{y,k}^{2},
\qquad
J_{xy}(\mathbf{U})
=
\sum_{k=0}^{K-1} U_{x,k}U_{y,k}.
\label{eq:structure_tensor_components}
\end{equation}
Here, $J_{xx}$ and $J_{yy}$ measure local gradient energy along the horizontal and vertical axes, while $J_{xy}$ captures their correlation. Compared with directly using raw gradients, the structure tensor provides a more stable second-order representation of local anisotropic boundary patterns.

Two complementary LS components are then derived from the structure tensor: Local Structure Magnitude and Local Structure Orientation.

\paragraph{Local Structure Magnitude.}
LSM measures the strength and reliability of local anisotropic transition patterns. It is defined as
\begin{equation}
E(\mathbf{U})
=
\sqrt{
\left(J_{xx}(\mathbf{U})-J_{yy}(\mathbf{U})\right)^2
+
\left(2J_{xy}(\mathbf{U})\right)^2
+
\varepsilon
}.
\label{eq:local_structure_magnitude}
\end{equation}
A larger value of $E(\mathbf{U})$ indicates a stronger and more dominant local boundary structure, while a smaller value corresponds to weak or ambiguous structural evidence.

Since the absolute scale of $E(\mathbf{U})$ may vary across samples and models, we use its normalized form:
\begin{equation}
\hat{\mathbf{E}}(\mathbf{U})
=
\frac{E(\mathbf{U})}{\max E(\mathbf{U})+\varepsilon},
\label{eq:normalized_local_structure_magnitude}
\end{equation}
where the maximum is computed over the spatial region of each training sample. This normalization allows the magnitude term to focus on relative local structural saliency rather than absolute Sobel response scale.

\paragraph{Local Structure Orientation.}
LSO describes the dominant geometric orientation of the local boundary structure. Instead of explicitly performing eigendecomposition of the $2\times2$ structure tensor, we use the following double-angle representation:
\begin{equation}
\mathbf{O}(\mathbf{U})
=
\frac{
\left(
J_{xx}(\mathbf{U})-J_{yy}(\mathbf{U}),
\,
2J_{xy}(\mathbf{U})
\right)
}{
\sqrt{
\left(J_{xx}(\mathbf{U})-J_{yy}(\mathbf{U})\right)^2
+
\left(2J_{xy}(\mathbf{U})\right)^2
+
\varepsilon
}
}.
\label{eq:local_structure_orientation}
\end{equation}
This representation encodes orientation rather than signed vector direction, and is therefore invariant to direction reversal. This property is desirable for semantic boundary modeling, since the same local boundary pattern should have a consistent orientation regardless of which opposite direction is chosen along the boundary.

By substituting $\mathbf{U}=\mathbf{P}$ and $\mathbf{U}=\mathbf{Y}^{\mathrm{sm}}$, we obtain the LS representations for prediction and target:
\begin{equation}
\hat{\mathbf{E}}_{\mathrm{p}}=\hat{\mathbf{E}}(\mathbf{P}),
\quad
\hat{\mathbf{E}}_{\mathrm{y}}=\hat{\mathbf{E}}(\mathbf{Y}^{\mathrm{sm}}),
\quad
\mathbf{O}_{\mathrm{p}}=\mathbf{O}(\mathbf{P}),
\quad
\mathbf{O}_{\mathrm{y}}=\mathbf{O}(\mathbf{Y}^{\mathrm{sm}}).
\label{eq:prediction_target_ls}
\end{equation}

\subsection{LS consistency loss}

Based on the above representation, LS regularization enforces consistency between prediction and target in both magnitude and orientation. Since not all boundary-buffer pixels provide equally reliable structural information, we use the normalized target magnitude to modulate the supervision strength:
\begin{equation}
\mathbf{W}_{\mathrm{ls}}
=
\mathbf{B}\odot \hat{\mathbf{E}}_{\mathrm{y}},
\label{eq:local_structure_weight}
\end{equation}
where $\odot$ denotes element-wise multiplication. This weighting restricts the LS loss to boundary-buffer regions and assigns larger weights to pixels with stronger target structural evidence.

The LSM consistency loss is defined as
\begin{equation}
\mathcal{L}_{\mathrm{ls}}^{\mathrm{mag}}
=
\frac{
\sum_{u,v}
\mathbf{W}_{\mathrm{ls}}(u,v)
\left|
\hat{\mathbf{E}}_{\mathrm{p}}(u,v)
-
\hat{\mathbf{E}}_{\mathrm{y}}(u,v)
\right|
}{
\sum_{u,v}\mathbf{W}_{\mathrm{ls}}(u,v)+\varepsilon
}.
\label{eq:lsm_loss}
\end{equation}
This term encourages the prediction to reproduce the target's local structural strength around semantic boundaries.

The LSO consistency loss is defined as
\begin{equation}
\mathcal{L}_{\mathrm{ls}}^{\mathrm{ori}}
=
\frac{
\sum_{u,v}
\mathbf{W}_{\mathrm{ls}}(u,v)
\left[
1-
\left\langle
\mathbf{O}_{\mathrm{p}}(u,v),
\mathbf{O}_{\mathrm{y}}(u,v)
\right\rangle
\right]
}{
\sum_{u,v}\mathbf{W}_{\mathrm{ls}}(u,v)+\varepsilon
},
\label{eq:lso_loss}
\end{equation}
where $\langle\cdot,\cdot\rangle$ denotes the inner product between two normalized LSO descriptors. This term encourages the predicted local boundary orientation to be aligned with the target orientation.

The final LS loss combines the two complementary consistency terms:
\begin{equation}
\mathcal{L}_{\mathrm{ls}}
=
\mathcal{L}_{\mathrm{ls}}^{\mathrm{mag}}
+
\mathcal{L}_{\mathrm{ls}}^{\mathrm{ori}}.
\label{eq:ls_loss}
\end{equation}
Therefore, LS regularization provides joint supervision on both the strength and orientation of local semantic transitions.

\vspace{-0.2cm}
\subsection{Overall training objective}

The final training objective is formulated as
\begin{equation}
\mathcal{L}
=
\mathcal{L}_{\mathrm{ce}}
+
\lambda_{\mathrm{ls}}\mathcal{L}_{\mathrm{ls}},
\label{eq:overall_loss}
\end{equation}
where $\mathcal{L}_{\mathrm{ce}}$ denotes the standard pixel-wise CE loss, and $\lambda_{\mathrm{ls}}$ controls the contribution of LS regularization. In this work, $\lambda_{\mathrm{ls}}$ is selected from $\{0.03, 0.1, 0.3, 1.0\}$. The proposed LS loss is used only during training. During inference, the segmentation model remains unchanged and follows the same procedure as the CE baseline, introducing no additional inference cost.

\vspace{-0.2cm}
\section{Experiments}

\subsection{Experimental Setup}

\paragraph{Datasets.}
We evaluate the proposed method on four datasets, namely \textbf{ADE20K}~\citep{Zhou2017ADE20K}, \textbf{COCO}~\citep{lin2014coco}, \textbf{Cityscapes}~\citep{Cordts2016Cityscapes}, and \textbf{ISPRS-Potsdam}~\citep{rottensteiner2012isprs}. ADE20K, COCO, and Cityscapes are widely used semantic segmentation benchmarks in generic computer vision, covering scene parsing, object-centric settings, and urban street scenes, respectively. For these three datasets, we use their official train/validation splits. For ISPRS-Potsdam, a high-resolution remote sensing benchmark with fine structural details, we randomly construct a 6:4 train--validation split once and keep it fixed across all experiments.

\vspace{-0.2cm}
\paragraph{Models.}
Our method is evaluated on VFM-based segmentation models with different pretrained backbones and decoders. Specifically, we consider DINOv2-Small/Base~\citep{Oquab2024DINOv2}, DINOv3-Small/Base~\citep{Simeoni2025DINOv3}, and RADIOv2.5-Base~\citep{Heinrich2025RADIOv25} as backbones, combined with Linear, UPerNet~\citep{Xiao2018UPerNet}, and DPT~\citep{Ranftl2021DPT} decoders.

\vspace{-0.2cm}
\paragraph{Training protocol and evaluation metrics.}
\begin{revision}
In the main experiments, each VFM backbone and decoder are jointly fine-tuned end-to-end. We use AdamW with $\beta=(0.9,0.999)$, weight decay $0.01$, backbone/decoder learning rates $5\times10^{-6}/2\times10^{-4}$, and polynomial decay with power $0.9$. Training uses four A100 GPUs; per-GPU batch sizes are 8 for ADE20K, COCO, and ISPRS-Potsdam, and 4 for Cityscapes. CE and CE+LS share initialization, sampling, augmentation, and optimization settings within each configuration. Table~\ref{tab:training_configuration} reports actual patch-aligned crops and training budgets. LS adds no trainable parameters and is discarded at inference. Trainable parameter counts and frozen-encoder controls appear in Appendix~\ref{app:training_details}.

\end{revision}

\begin{revision}
The boundary-buffer size is fixed globally to $k_b=3$, with $3\times3$ Sobel filters; target smoothing uses a $3\times3$ mean filter. Only $\lambda_{\mathrm{ls}}$ is selected from $\{0.03,0.1,0.3,1.0\}$ on validation data (Appendix~\ref{app:hyperparameter_experiments}); buffer-size sensitivity appears in Appendix~\ref{app:buffer_sensitivity}. Main comparisons share seed 12345, with three-seed results in Appendix~\ref{app:multi_seed}. We report mIoU and Boundary mIoU (B-mIoU)~\citep{Cheng2021BoundaryIoU}, using a boundary width of 2\% of image height and width.

\begin{table}[ht]
\centering\small
\caption{Actual crops, class counts, and training budgets. Global batch sizes are 32, except 16 for Cityscapes.}
\label{tab:training_configuration}
\setlength{\tabcolsep}{4pt}
\begin{tabular}{lcccc}
\toprule
Dataset & Classes & DINOv2 crop & DINOv3 / RADIO crop & Epochs \\
\midrule
ADE20K &150& $518\times518$ & $512\times512$ &60\\
COCO &81& $518\times518$ & $512\times512$ &20\\
Cityscapes &19& $798\times798$ & $800\times800$ &180\\
ISPRS-Potsdam &6& $518\times518$ & $512\times512$ &60\\
\bottomrule
\end{tabular}
\end{table}

\end{revision}

\subsection{Ablation Study}
We first conduct an ablation study to examine the contribution of different components in the proposed LS regularization. Specifically, we evaluate its magnitude term LSM, orientation term LSO, and their combination, i.e., the full LS loss, on ADE20K and ISPRS-Potsdam with DINOv2-Small/Base + UPerNet. 
As shown in Table~\ref{tab:loss_ablation}, both LSM and LSO improve over the CE baseline, indicating that local-structure supervision provides useful information beyond pixel-wise classification. The magnitude term yields larger B-mIoU gains, suggesting that LSM is effective in strengthening boundary responses. The orientation term also brings consistent improvements, showing that LSO helps regularize the directional organization of local boundary structures.

\vspace{-0.2cm}
\begin{table*}[h]
\centering
\small
\setlength{\tabcolsep}{5pt}
\renewcommand{\arraystretch}{1.05}
\caption{Ablation study of different components in LS, including the magnitude component LSM, the orientation component LSO, and their combination (LSM+LSO, i.e., the full LS loss)}
\label{tab:loss_ablation}
\resizebox{\textwidth}{!}{
\begin{tabular}{l|ll|ll|ll|ll}
\toprule
\multirow{2}{*}{Loss Component}
& \multicolumn{2}{c|}{\shortstack[c]{ADE20K\\[-1pt]\scriptsize DINOv2-S + UPerNet}}
& \multicolumn{2}{c|}{\shortstack[c]{ADE20K\\[-1pt]\scriptsize DINOv2-B + UPerNet}}
& \multicolumn{2}{c|}{\shortstack[c]{ISPRS-Potsdam\\[-1pt]\scriptsize DINOv2-S + UPerNet}}
& \multicolumn{2}{c}{\shortstack[c]{ISPRS-Potsdam\\[-1pt]\scriptsize DINOv2-B + UPerNet}} \\
\cmidrule(lr){2-3}\cmidrule(lr){4-5}\cmidrule(lr){6-7}\cmidrule(lr){8-9}
& mIoU & B-mIoU & mIoU & B-mIoU & mIoU & B-mIoU & mIoU & B-mIoU \\
\midrule
CE
& 49.50 & 38.41
& 54.50 & 43.19
& 81.09 & 59.03
& 81.53 & 60.24 \\

+LSM
& 50.02 \ogain{+0.52} & 39.50 \ogain{+1.09}
& 55.14 \ogain{+0.64} & 44.54 \ogain{+1.35}
& 81.29 \ogain{+0.20} & 60.16 \ogain{+1.13}
& 81.57 \ogain{+0.04} & 60.98 \ogain{+0.74} \\

+LSO
& 49.72 \ogain{+0.22} & 38.93 \ogain{+0.52}
& 54.66 \ogain{+0.16} & 43.82 \ogain{+0.63}
& 81.43 \ogain{+0.34} & 59.55 \ogain{+0.52}
& 82.02 \ogain{+0.49} & 60.73 \ogain{+0.49} \\

\rowcolor{oursrow}
+LSM+LSO (full LS)
& \textbf{50.04} \ogain{+0.54} & \textbf{40.08} \ogain{+1.67}
& \textbf{55.44} \ogain{+0.94} & \textbf{45.06} \ogain{+1.87}
& \textbf{81.77} \ogain{+0.68} & \textbf{60.68} \ogain{+1.65}
& \textbf{82.21} \ogain{+0.68} & \textbf{61.65} \ogain{+1.41} \\
\bottomrule
\end{tabular}
}
\end{table*}
\vspace{-0.2cm}

Combining the two terms achieves the best overall performance across all four settings. The full LS loss improves B-mIoU over CE by $+1.67$, $+1.87$, $+1.65$, and $+1.41$, respectively, consistently outperforming either term alone. These results confirm that LSM and LSO are complementary: LSM enhances local transition strength, while LSO encourages coherent boundary orientation. Their joint use provides more complete local-structure supervision and makes LS an effective plug-in training regularizer without introducing inference overhead.

\begin{revision}
A practical cost analysis in Appendix~\ref{app:training_complexity} reports 16.15\%/5.00\% training-time and 21.26\%/0.38\% memory overhead on ADE20K/Cityscapes, with no inference overhead.

\end{revision}

\subsection{Model Generalization Experiments and Qualitative Analysis}

\subsubsection{Different VFM backbones with a unified decoder}
\begin{table*}[h]
\centering
\small
\setlength{\tabcolsep}{4pt}
\caption{Comparison under different VFM backbones with a unified decoder (UPerNet). CE+LS denotes CE augmented with the proposed local structure regularization. Values in parentheses indicate the improvement over the corresponding CE baseline. Best results under each metric are in bold.}
\label{tab:backbone_comparison}
\resizebox{\textwidth}{!}{
\begin{tabular}{ll|l|ll|ll|ll|ll}
\toprule
\multirow{2}{*}{Backbone} & \multirow{2}{*}{Variant} & \multirow{2}{*}{Method}
& \multicolumn{2}{c|}{ADE20K}
& \multicolumn{2}{c|}{COCO}
& \multicolumn{2}{c|}{Cityscapes}
& \multicolumn{2}{c}{ISPRS-Potsdam} \\
\cmidrule(lr){4-5}\cmidrule(lr){6-7}\cmidrule(lr){8-9}\cmidrule(lr){10-11}
& & & mIoU & B-mIoU & mIoU & B-mIoU & mIoU & B-mIoU & mIoU & B-mIoU \\
\midrule
\multirow{2}{*}{DINOv2} & \multirow{2}{*}{Small} & CE
& 49.50 & 38.41 & 64.21 & 44.21 & 81.79 & 77.56 & 81.09 & 59.03 \\
& & CE+LS
& 50.04 \ogain{+0.54} & 40.08 \ogain{+1.67} & 64.66 \ogain{+0.45} & 44.80 \ogain{+0.59} & 82.27 \ogain{+0.48} & 78.23 \ogain{+0.67} & 81.77 \ogain{+0.68} & 60.68 \ogain{+1.65} \\
\midrule
\multirow{2}{*}{DINOv2} & \multirow{2}{*}{Base} & CE
& 54.50 & 43.19 & 67.28 & 47.97 & 83.55 & 79.79 & 81.53 & 60.24 \\
& & CE+LS
& \textbf{55.44} \ogain{+0.94} & \textbf{45.06} \ogain{+1.87} & \textbf{67.74} \ogain{+0.46} & \textbf{49.41} \ogain{+1.44} & \textbf{83.93} \ogain{+0.38} & \textbf{80.25} \ogain{+0.46} & \textbf{82.21} \ogain{+0.68} & \textbf{61.65} \ogain{+1.41} \\
\midrule
\multirow{2}{*}{DINOv3} & \multirow{2}{*}{Small} & CE
& 47.33 & 35.41 & 62.23 & 41.46 & 80.43 & 75.84 & 79.25 & 55.96 \\
& & CE+LS
& 48.29 \ogain{+0.96} & 37.00 \ogain{+1.59} & 62.55 \ogain{+0.32} & 42.33 \ogain{+0.87} & 80.77 \ogain{+0.34} & 76.31 \ogain{+0.47} & 80.17 \ogain{+0.92} & 57.76 \ogain{+1.80} \\
\midrule
\multirow{2}{*}{DINOv3} & \multirow{2}{*}{Base} & CE
& 51.96 & 40.51 & 66.69 & 46.49 & 82.51 & 78.56 & 80.85 & 58.49 \\
& & CE+LS
& 53.43 \ogain{+1.47} & 42.49 \ogain{+1.98} & 67.18 \ogain{+0.49} & 47.60 \ogain{+1.11} & 82.96 \ogain{+0.45} & 79.18 \ogain{+0.62} & 81.62 \ogain{+0.77} & 59.96 \ogain{+1.47} \\
\midrule
RADIO- & \multirow{2}{*}{Base} & CE
& 49.98 & 38.68 & 63.07 & 41.92 & 81.48 & 77.05 & 80.55 & 57.59 \\
v2.5 & & CE+LS
& 51.29 \ogain{+1.31} & 40.55 \ogain{+1.87} & 63.88 \ogain{+0.81} & 43.24 \ogain{+1.32} & 81.98 \ogain{+0.50} & 77.94 \ogain{+0.89} & 81.13 \ogain{+0.58} & 59.27 \ogain{+1.68} \\
\bottomrule
\end{tabular}
}
\end{table*}

We further evaluate the proposed LS regularization under different VFM backbones while fixing the decoder to UPerNet. Specifically, we consider five mainstream backbone variants, namely DINOv2-Small, DINOv2-Base, DINOv3-Small, DINOv3-Base, and RADIOv2.5, and conduct experiments on all four datasets: ADE20K, COCO, Cityscapes, and ISPRS-Potsdam. Following UniMatch V2 \citep{yang2025unimatch}, the CE baseline on Cityscapes uses the OHEM variant~\citep{shrivastava2016training}.

The results are reported in Table~\ref{tab:backbone_comparison}. LS consistently improves both mIoU and B-mIoU across all tested VFM backbones and datasets, with more pronounced gains on boundary-sensitive metrics. The best B-mIoU improvements reach 1.98 on ADE20K, 1.44 on COCO, 0.89 on Cityscapes, and 1.80 on ISPRS-Potsdam, while the mIoU gains reach up to 1.47, 0.81, 0.50, and 0.92, respectively. Under the best-performing DINOv2-Base + UPerNet setting, CE+LS achieves the best performance on all four datasets. These results demonstrate that LS effectively enhances local boundary-structure modeling and generalizes across different pretrained visual representations.

The consistent boundary gains across strong VFM backbones show that pretrained region-level semantics alone are not sufficient for producing coherent boundary structures in dense prediction, which further supports our motivation to explicitly supervise local structures along semantic boundaries.

\subsubsection{Different decoders with a unified backbone}
We further evaluate the compatibility of LS with different segmentation decoders by fixing the backbone to DINOv2-Base and comparing Linear, UPerNet, and DPT. These decoders represent different levels of prediction capacity: Linear is a lightweight projection head, UPerNet emphasizes multi-scale contextual aggregation, and DPT is designed for detail-preserving dense prediction from transformer features. 

\begin{table*}[h]
\centering
\small
\setlength{\tabcolsep}{4pt}
\caption{Comparison under different decoders with a unified backbone (DINOv2-Base). CE+LS denotes CE augmented with the proposed local structure regularization. Values in parentheses indicate the improvement over the corresponding CE baseline. Best results under each metric are in bold.}
\label{tab:decoder_comparison}
\resizebox{\textwidth}{!}{
\begin{tabular}{l|l|ll|ll|ll|ll}
\toprule
\multirow{2}{*}{Decoder} & \multirow{2}{*}{Method}
& \multicolumn{2}{c|}{ADE20K}
& \multicolumn{2}{c|}{COCO}
& \multicolumn{2}{c|}{Cityscapes}
& \multicolumn{2}{c}{ISPRS-Potsdam} \\
\cmidrule(lr){3-4}\cmidrule(lr){5-6}\cmidrule(lr){7-8}\cmidrule(lr){9-10}
& & mIoU & B-mIoU & mIoU & B-mIoU & mIoU & B-mIoU & mIoU & B-mIoU \\
\midrule
\multirow{2}{*}{Linear} & CE
& 53.98 & 42.67 & 66.17 & 46.32 & 82.92 & 79.06 & 80.98 & 59.13 \\
& CE+LS
& 54.42 \ogain{+0.44} & 43.28 \ogain{+0.61} & 66.27 \ogain{+0.10} & 47.18 \ogain{+0.86} & 83.20 \ogain{+0.28} & 79.51 \ogain{+0.45} & 81.27 \ogain{+0.29} & 60.40 \ogain{+1.27} \\
\midrule
\multirow{2}{*}{UPerNet} & CE
& 54.50 & 43.19 & 67.28 & 47.97 & 83.55 & 79.79 & 81.53 & 60.24 \\
& CE+LS
& \textbf{55.44} \ogain{+0.94} & \textbf{45.06} \ogain{+1.87} & \textbf{67.74} \ogain{+0.46} & \textbf{49.41} \ogain{+1.44} & 83.93 \ogain{+0.38} & 80.25 \ogain{+0.46} & \textbf{82.21} \ogain{+0.68} & 61.65 \ogain{+1.41} \\
\midrule
\multirow{2}{*}{DPT} & CE
& 53.40 & 42.05 & 66.23 & 46.32 & 84.82 & 81.24 & 81.71 & 60.76 \\
& CE+LS
& 54.17 \ogain{+0.77} & 43.27 \ogain{+1.22} & 66.52 \ogain{+0.29} & 48.02 \ogain{+1.70} & \textbf{85.11} \ogain{+0.29} & \textbf{81.64} \ogain{+0.40} & 82.13 \ogain{+0.42} & \textbf{61.85} \ogain{+1.09} \\
\bottomrule
\end{tabular}
}
\end{table*}
As shown in Table~\ref{tab:decoder_comparison}, UPerNet achieves the best results on ADE20K and COCO, where object-level features are important, while DPT performs the best on Cityscapes and obtains the highest B-mIoU on ISPRS-Potsdam, reflecting its advantage in preserving fine spatial details. More importantly, LS consistently improves all decoder baselines, especially on boundary-sensitive metrics. B-mIoU improves by 0.61--1.87 on ADE20K, 0.86--1.70 on COCO, 0.40--0.46 on Cityscapes, and 1.09--1.41 on ISPRS-Potsdam, while mIoU also increases consistently. The gains are generally larger with UPerNet and DPT than with Linear, suggesting that stronger decoders can benefit more from the proposed local-structure supervision.

\subsubsection{Interpretability and qualitative analysis}
\begin{figure}[h]
    \centering
    \includegraphics[width=1.0\linewidth]{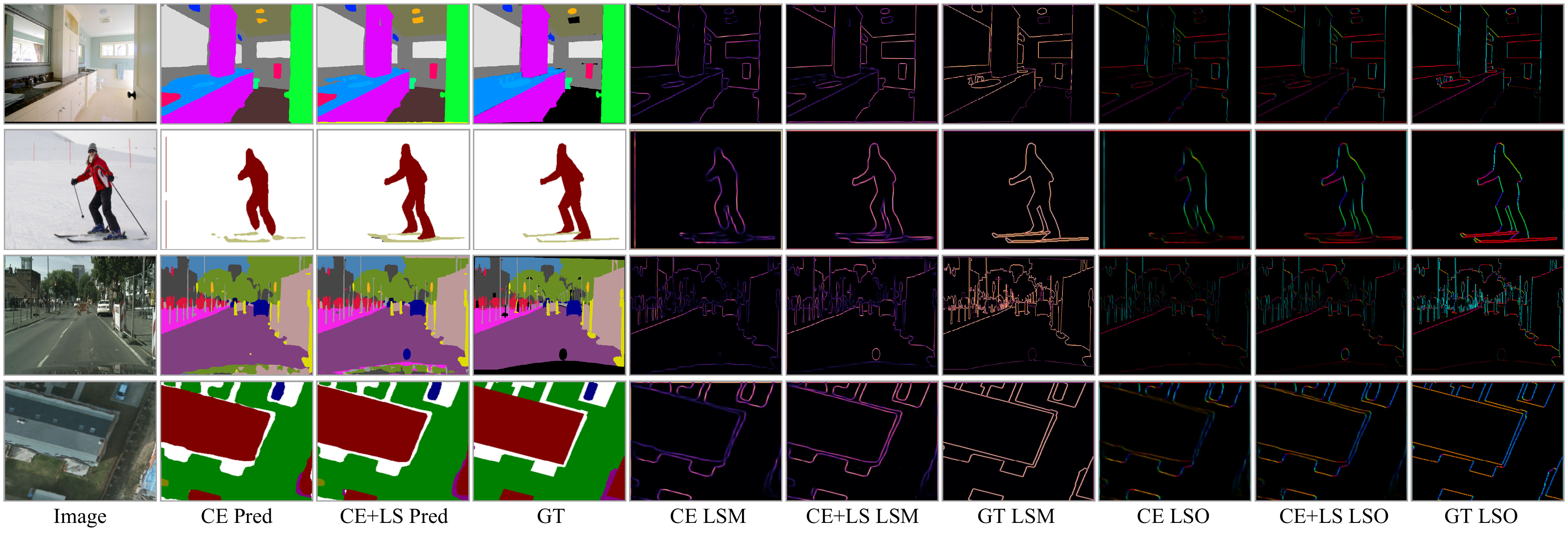}
    \caption{Visual comparison of CE and CE+LS under the DINOv2-Base + UPerNet setting. Rows 1--4 correspond to ADE20K, COCO, Cityscapes, and ISPRS-Potsdam, respectively. LSM and LSO are visualized following the magnitude and orientation indicators in Fig.~\ref{fig:motivation}. LS produces stronger boundary LSM responses and more coherent LSO fields aligned with the GT.}
    \label{fig:visual_samples}
\end{figure}

To further examine the effect of LS on local boundary structures, we visualize qualitative results under the best-performing DINOv2-Base + UPerNet setting in Fig.~\ref{fig:visual_samples}.
Compared with CE, CE+LS produces stronger boundary LSM responses and more coherent LSO fields aligned with the GT, leading to clearer boundaries and more consistent local geometric structures. This indicates that LS enhances boundary-structure learning beyond pixel-wise classification.

\begin{revision}

\paragraph{Physical interpretation of LSM and LSO.}
A semantic boundary corresponds to a spatial transition between class probabilities. LSM and LSO capture two complementary properties: \emph{how strong and distinct the transition is}, and \emph{in which spatial direction it occurs}. Sobel operators measure horizontal and vertical probability changes in each semantic channel. The structure tensor aggregates these responses into a sign-invariant description of local transition geometry. \textbf{LSM} measures the strength of the dominant anisotropic transition: a sharp, directionally coherent transition produces a strong response, whereas a weak or ambiguous transition generally produces a lower response. \textbf{LSO} describes the dominant direction of probability change, which is normal to the boundary rather than tangent to the contour. Its double-angle representation treats opposite gradient directions as equivalent, since they describe the same unoriented boundary. For example, across a vertical boundary, class probabilities mainly change horizontally. The horizontal Sobel response therefore dominates, and LSO indicates a horizontal transition axis corresponding to the vertical contour. Together, LSM and LSO regularize transition strength and directional consistency. Although represented as spatial maps, both descriptors depend on neighboring probabilities and aggregate information across semantic channels, thereby constraining local structure beyond independent pixel classification. Further derivations appear in Appendix~\ref{app:interpretation}.

\end{revision}

\subsection{Comparison with Boundary- and Topology-related Losses}
After verifying that LS generalizes across different VFM backbones and decoders, we further compare it with representative boundary- and topology-related losses to examine whether explicit local-structure regularization provides a stronger supervision signal. These baselines include Boundary loss~\citep{kervadec2019boundary}, DistanceMap loss~\citep{caliva2019distance}, clDice~\citep{Shit2021clDice}, ABL~\citep{Wang2022ABL}, Boundary DoU~\citep{sun2023bdou}, BUS~\citep{choe2024open}, and Log-Hausdorff loss~\citep{rao2025spatial}.
For BUS, we use its dilation-erosion contrastive objective as a supervised structure-aware baseline. All methods are added to the same CE baseline, with loss weights selected on the validation set and identical training protocols for fair comparison.

As shown in Table~\ref{tab:boundary_loss_comparison}, existing boundary- and topology-related losses do not consistently improve the CE baseline across datasets. Some methods improve specific metrics on certain datasets, but their gains are often limited or unstable, and several losses even lead to performance degradation. In contrast, LS consistently improves all four datasets in terms of both mIoU and B-mIoU, with particularly clear gains on boundary-sensitive B-mIoU. 
These results demonstrate that LS provides more stable and effective boundary-aware supervision than existing boundary- and topology-related losses, confirming the robustness and effectiveness of the proposed local structure regularization.

\begin{revision}
Appendices~\ref{app:native_models} and~\ref{app:sobel_control} additionally evaluate native segmentation models and direct Sobel matching. Additional results in Appendix~\ref{app:region_level_results} show that LS is also complementary to region-level losses such as Dice and Lov{\'a}sz, bringing further gains when combined with them.

\end{revision}

\vspace{-0.2cm}
\begin{table*}[h]
\centering
\small
\setlength{\tabcolsep}{3pt}
\renewcommand{\arraystretch}{1.05}
\caption{Comparison with different boundary- and topology-related losses. For each dataset, we use the backbone--decoder combination corresponding to the best baseline result in Tables~\ref{tab:backbone_comparison} and \ref{tab:decoder_comparison}. Values in parentheses indicate the improvement over the CE baseline. Best results are in bold.}
\label{tab:boundary_loss_comparison}
\resizebox{\textwidth}{!}{
\begin{tabular}{l|ll|ll|ll|ll}
\toprule
\multirow{2}{*}{Boundary/Topology Loss}
& \multicolumn{2}{c|}{\shortstack[c]{ADE20K\\[-1pt]\scriptsize DINOv2-B + UPerNet}}
& \multicolumn{2}{c|}{\shortstack[c]{COCO\\[-1pt]\scriptsize DINOv2-B + UPerNet}}
& \multicolumn{2}{c|}{\shortstack[c]{Cityscapes\\[-1pt]\scriptsize DINOv2-B + DPT}}
& \multicolumn{2}{c}{\shortstack[c]{ISPRS-Potsdam\\[-1pt]\scriptsize DINOv2-B + DPT}} \\
\cmidrule(lr){2-3}\cmidrule(lr){4-5}\cmidrule(lr){6-7}\cmidrule(lr){8-9}
& mIoU & B-mIoU & mIoU & B-mIoU & mIoU & B-mIoU & mIoU & B-mIoU \\
\midrule

CE
& 54.50 & 43.19
& 67.28 & 47.97
& 84.82 & 81.24
& 81.71 & 60.76 \\
\midrule

+Boundary~\citep{kervadec2019boundary}
& 54.33 \ggain{-0.17} & 43.16 \ggain{-0.03}
& 67.11 \ggain{-0.17} & 47.94 \ggain{-0.03}
& 84.56 \ggain{-0.26} & 80.95 \ggain{-0.29}
& 81.66 \ggain{-0.05} & 60.88 \ogain{+0.12} \\

+DistanceMap~\citep{caliva2019distance}
& 53.68 \ggain{-0.82} & 42.03 \ggain{-1.16}
& 66.85 \ggain{-0.43} & 47.64 \ggain{-0.33}
& 83.52 \ggain{-1.30} & 79.82 \ggain{-1.42}
& 81.55 \ggain{-0.16} & 60.30 \ggain{-0.46} \\

+clDice~\citep{Shit2021clDice}
& 53.54 \ggain{-0.96} & 41.72 \ggain{-1.47}
& 66.29 \ggain{-0.99} & 46.51 \ggain{-1.46}
& 83.12 \ggain{-1.70} & 79.08 \ggain{-2.16}
& 80.84 \ggain{-0.87} & 58.52 \ggain{-2.24} \\

+ABL~\citep{Wang2022ABL}
& 54.91 \ogain{+0.41} & 43.44 \ogain{+0.25}
& 67.03 \ggain{-0.25} & 47.87 \ggain{-0.10}
& 84.62 \ggain{-0.20} & 81.00 \ggain{-0.24}
& 81.82 \ogain{+0.11} & 60.91 \ogain{+0.15} \\

+Boundary DoU~\citep{sun2023bdou}
& 55.11 \ogain{+0.61} & 44.03 \ogain{+0.84}
& 67.40 \ogain{+0.12} & 48.28 \ogain{+0.31}
& 85.05 \ogain{+0.23} & 81.51 \ogain{+0.27}
& 81.98 \ogain{+0.27} & 61.38 \ogain{+0.62} \\

+BUS~\citep{choe2024open}
& 51.69 \ggain{-2.81} & 39.50 \ggain{-3.69}
& 63.71 \ggain{-3.57} & 44.09 \ggain{-3.88}
& 80.60 \ggain{-4.22} & 76.20 \ggain{-5.04}
& 76.36 \ggain{-5.35} & 51.63 \ggain{-9.13} \\

+Log-Hausdorff~\citep{rao2025spatial}
& 54.30 \ggain{-0.20} & 43.06 \ggain{-0.13}
& 66.99 \ggain{-0.29} & 47.74 \ggain{-0.23}
& 84.68 \ggain{-0.14} & 80.97 \ggain{-0.27}
& 81.53 \ggain{-0.18} & 59.94 \ggain{-0.82} \\

\rowcolor{oursrow}
+LS (ours)
& \textbf{55.44} \ogain{+0.94} & \textbf{45.06} \ogain{+1.87}
& \textbf{67.74} \ogain{+0.46} & \textbf{49.41} \ogain{+1.44}
& \textbf{85.11} \ogain{+0.29} & \textbf{81.64} \ogain{+0.40}
& \textbf{82.13} \ogain{+0.42} & \textbf{61.85} \ogain{+1.09} \\
\bottomrule
\end{tabular}
}
\end{table*}

\vspace{-0.3cm}
\section{Conclusion}
\vspace{-0.2cm}

In this paper, we proposed LS regularization for semantic segmentation. Unlike conventional pixel-wise supervision, LS explicitly models semantic boundaries as local transition structures and regularizes them through magnitude and orientation consistency derived from structure-tensor analysis. Extensive experiments across diverse datasets, VFM backbones, and decoders show that LS consistently improves boundary-sensitive performance while also enhancing overall mIoU. Comparisons with existing boundary losses further demonstrate the stability and effectiveness of LS.

One limitation is that the current LS formulation uses fixed structural scales and loss weights, while boundary patterns may vary across object sizes and scene complexity. Future work will explore adaptive LS estimation conditioned on local boundary complexity or prediction uncertainty. Nevertheless, LS already provides a simple, architecture-agnostic mechanism for improving local structure learning in semantic segmentation without changing the deployed inference model.
\clearpage
\begin{revision}
\section*{Acknowledgements and Disclosures}
\noindent\textbf{Funding.} This work was supported by both the Munich Center for Machine Learning (MCML) and the Science and Technology Development Fund (FDCT), Macao SAR, under the International Collaborative Research Grant (0001/2025/AIJ).

\noindent\textbf{Competing interests.} The authors declare no competing interests.

\end{revision}

{
    \small
    \bibliographystyle{ieeenat_fullname}
    \bibliography{reference}

@String(CVPR= {IEEE Conf. Comput. Vis. Pattern Recog.})

@String(ICCV= {Int. Conf. Comput. Vis.})

@String(ECCV= {Eur. Conf. Comput. Vis.})

@String(ICLR = {Int. Conf. Learn. Represent.})

@String(AAAI = {AAAI})

@String(CVPR  = {CVPR})

@String(ICCV  = {ICCV})

@String(ECCV  = {ECCV})

@String(ICLR  = {ICLR})

@article{Oquab2024DINOv2,
  title   = {DINOv2: Learning Robust Visual Features without Supervision},
  author={Oquab, Maxime and Darcet, Timoth{\'e}e and Moutakanni, Th{\'e}o and Vo, Huy and Szafraniec, Marc and Khalidov, Vasil and Fernandez, Pierre and Haziza, Daniel and Massa, Francisco and El-Nouby, Alaaeldin and others},
  journal = {Transactions on Machine Learning Research},
  year    = {2024}
}

@inproceedings{Strudel2021Segmenter,
  title     = {Segmenter: Transformer for Semantic Segmentation},
  author    = {Strudel, Robin and Garcia, Ricardo and Laptev, Ivan and Schmid, Cordelia},
  booktitle = {Proceedings of the IEEE/CVF International Conference on Computer Vision (ICCV)},
  pages     = {7262--7272},
  year      = {2021}
}

@inproceedings{Xie2021SegFormer,
  title     = {SegFormer: Simple and Efficient Design for Semantic Segmentation with Transformers},
  author    = {Xie, Enze and Wang, Wenhai and Yu, Zhiding and Anandkumar, Anima and Alvarez, Jose M. and Luo, Ping},
  booktitle = {Advances in Neural Information Processing Systems (NeurIPS)},
  volume    = {34},
  pages     = {12077--12090},
  year      = {2021}
}

@inproceedings{Cheng2022Mask2Former,
  title     = {Masked-attention Mask Transformer for Universal Image Segmentation},
  author    = {Cheng, Bowen and Misra, Ishan and Schwing, Alexander G. and Kirillov, Alexander and Girdhar, Rohit},
  booktitle = {Proceedings of the IEEE/CVF Conference on Computer Vision and Pattern Recognition (CVPR)},
  pages     = {1290--1299},
  year      = {2022}
}

@inproceedings{Takikawa2019GatedSCNN,
  title     = {Gated-SCNN: Gated Shape CNNs for Semantic Segmentation},
  author    = {Takikawa, Towaki and Acuna, David and Jampani, Varun and Fidler, Sanja},
  booktitle = {Proceedings of the IEEE/CVF International Conference on Computer Vision (ICCV)},
  pages     = {5229--5238},
  year      = {2019}
}

@inproceedings{Wang2022ABL,
  title     = {Active Boundary Loss for Semantic Segmentation},
  author    = {Wang, Chi and Zhang, Yunke and Cui, Miaomiao and Ren, Peiran and Yang, Yin and Xie, Xuansong and Hua, Xian-Sheng and Bao, Hujun and Xu, Weiwei},
  booktitle = {Proceedings of the AAAI Conference on Artificial Intelligence (AAAI)},
  volume    = {36},
  number    = {2},
  pages     = {2397--2405},
  year      = {2022}
}

@article{Kervadec2021BoundaryLoss,
  title   = {Boundary Loss for Highly Unbalanced Segmentation},
  author  = {Kervadec, Hoel and Bouchtiba, Jihene and Desrosiers, Christian and Granger, Eric and Dolz, Jose and Ben Ayed, Ismail},
  journal = {Medical Image Analysis},
  volume  = {67},
  pages   = {101851},
  year    = {2021}
}

@inproceedings{Shit2021clDice,
  title     = {clDice -- A Novel Topology-Preserving Loss Function for Tubular Structure Segmentation},
  author    = {Shit, Suprosanna and Paetzold, Johannes C. and Sekuboyina, Anjany and Ezhov, Ivan and Unger, Alexander and Zhylka, Andrey and Pluim, Josien P. W. and Bauer, Ulrich and Menze, Bjoern H.},
  booktitle = {Proceedings of the IEEE/CVF Conference on Computer Vision and Pattern Recognition (CVPR)},
  pages     = {16560--16569},
  year      = {2021}
}

@inproceedings{Cheng2021BoundaryIoU,
  title     = {Boundary IoU: Improving Object-Centric Image Segmentation Evaluation},
  author    = {Cheng, Bowen and Girshick, Ross and Doll{\'a}r, Piotr and Berg, Alexander C. and Kirillov, Alexander},
  booktitle = {Proceedings of the IEEE/CVF Conference on Computer Vision and Pattern Recognition (CVPR)},
  pages     = {15334--15342},
  year      = {2021}
}

@inproceedings{Dosovitskiy2021ViT,
  title     = {An Image is Worth 16x16 Words: Transformers for Image Recognition at Scale},
  author    = {Dosovitskiy, Alexey and Beyer, Lucas and Kolesnikov, Alexander and Weissenborn, Dirk and Zhai, Xiaohua and Unterthiner, Thomas and Dehghani, Mostafa and Minderer, Matthias and Heigold, Georg and Gelly, Sylvain and Uszkoreit, Jakob and Houlsby, Neil},
  booktitle = {International Conference on Learning Representations (ICLR)},
  year      = {2021}
}

@inproceedings{He2022MAE,
  title     = {Masked Autoencoders Are Scalable Vision Learners},
  author    = {He, Kaiming and Chen, Xinlei and Xie, Saining and Li, Yanghao and Doll{\'a}r, Piotr and Girshick, Ross},
  booktitle = {Proceedings of the IEEE/CVF Conference on Computer Vision and Pattern Recognition (CVPR)},
  pages     = {16000--16009},
  year      = {2022}
}

@article{Simeoni2025DINOv3,
  title   = {DINOv3},
  author  = {Sim{\'e}oni, Oriane and Vo, Huy V. and Seitzer, Maximilian and Baldassarre, Federico and Oquab, Maxime and Jose, Cijo and Khalidov, Vasil and Szafraniec, Marc and Yi, Seungeun and Ramamonjisoa, Micha{\"e}l and Massa, Francisco and Haziza, Daniel and Wehrstedt, Luca and Wang, Jianyuan and Darcet, Timoth{\'e}e and Moutakanni, Th{\'e}o and Sentana, Leonel and Roberts, Claire and Vedaldi, Andrea and Tolan, Jamie and Brandt, John and Couprie, Camille and Mairal, Julien and J{\'e}gou, Herv{\'e} and Labatut, Patrick and Bojanowski, Piotr},
  journal = {arXiv preprint arXiv:2508.10104},
  year    = {2025}
}

@inproceedings{Heinrich2025RADIOv25,
  title     = {RADIOv2.5: Improved Baselines for Agglomerative Vision Foundation Models},
  author    = {Heinrich, Greg and Ranzinger, Mike and Yin, Hongxu and Lu, Yao and Kautz, Jan and Tao, Andrew and Catanzaro, Bryan and Molchanov, Pavlo},
  booktitle = {Proceedings of the IEEE/CVF Conference on Computer Vision and Pattern Recognition (CVPR)},
  year      = {2025}
}

@inproceedings{Xiao2018UPerNet,
  title     = {Unified Perceptual Parsing for Scene Understanding},
  author    = {Xiao, Tete and Liu, Yingcheng and Zhou, Bolei and Jiang, Yuning and Sun, Jian},
  booktitle = {Proceedings of the European Conference on Computer Vision (ECCV)},
  pages     = {418--434},
  year      = {2018}
}

@inproceedings{Ranftl2021DPT,
  title     = {Vision Transformers for Dense Prediction},
  author    = {Ranftl, Ren{\'e} and Bochkovskiy, Alexey and Koltun, Vladlen},
  booktitle = {Proceedings of the IEEE/CVF International Conference on Computer Vision (ICCV)},
  pages     = {12179--12188},
  year      = {2021}
}

@inproceedings{Chen2023ViTAdapter,
  title     = {Vision Transformer Adapter for Dense Predictions},
  author    = {Chen, Zhe and Duan, Yuchen and Wang, Wenhai and He, Junjun and Lu, Tong and Dai, Jifeng and Qiao, Yu},
  booktitle = {International Conference on Learning Representations (ICLR)},
  year      = {2023}
}

@inproceedings{Berman2018Lovasz,
  title     = {The Lov{\'a}sz-Softmax Loss: A Tractable Surrogate for the Optimization of the Intersection-over-Union Measure in Neural Networks},
  author    = {Berman, Maxim and Rannen Triki, Amal and Blaschko, Matthew B.},
  booktitle = {Proceedings of the IEEE/CVF Conference on Computer Vision and Pattern Recognition (CVPR)},
  pages     = {4413--4421},
  year      = {2018}
}

@inproceedings{wen2025topology,
  title={Topology-preserving image segmentation with spatial-aware persistent feature matching},
  author={Wen, Bo and Zhang, Haochen and Bartsch, Dirk-Uwe G and Freeman, William and Nguyen, Truong and An, Cheolhong},
  booktitle={Proceedings of the IEEE/CVF International Conference on Computer Vision},
  pages={5762--5771},
  year={2025}
}

@inproceedings{an2025deep,
  title={A deep learning framework for boundary-aware semantic segmentation},
  author={An, Tai and Huang, Weiqiang and Xu, Da and He, Qingyuan and Hu, Jiacheng and Lou, Yujia},
  booktitle={2025 5th International Conference on Artificial Intelligence and Industrial Technology Applications (AIITA)},
  pages={886--890},
  year={2025},
  organization={IEEE}
}

@inproceedings{Zhou2017ADE20K,
  title     = {Scene Parsing Through ADE20K Dataset},
  author    = {Zhou, Bolei and Zhao, Hang and Puig, Xavier and Fidler, Sanja and Barriuso, Adela and Torralba, Antonio},
  booktitle = {Proceedings of the IEEE Conference on Computer Vision and Pattern Recognition (CVPR)},
  year      = {2017}
}

@inproceedings{lin2014coco,
  title={Microsoft coco: Common objects in context},
  author={Lin, Tsung-Yi and Maire, Michael and Belongie, Serge and Hays, James and Perona, Pietro and Ramanan, Deva and Doll{\'a}r, Piotr and Zitnick, C Lawrence},
  booktitle={European conference on computer vision},
  pages={740--755},
  year={2014},
  organization={Springer}
}

@inproceedings{Cordts2016Cityscapes,
  title     = {The Cityscapes Dataset for Semantic Urban Scene Understanding},
  author    = {Cordts, Marius and Omran, Mohamed and Ramos, Sebastian and Rehfeld, Timo and Enzweiler, Markus and Benenson, Rodrigo and Franke, Uwe and Roth, Stefan and Schiele, Bernt},
  booktitle = {Proceedings of the IEEE Conference on Computer Vision and Pattern Recognition (CVPR)},
  year      = {2016}
}

@article{rottensteiner2012isprs,
  title={The ISPRS benchmark on urban object classification and 3D building reconstruction},
  author={Rottensteiner, Franz and Sohn, Gunho and Jung, Jaewook and Gerke, Markus and Baillard, Caroline and Benitez, Sebastien and Breitkopf, Uwe},
  year={2012},
  publisher={G{\"o}ttingen: Copernicus GmbH}
}

@inproceedings{kervadec2019boundary,
  title={Boundary loss for highly unbalanced segmentation},
  author={Kervadec, Hoel and Bouchtiba, Jihene and Desrosiers, Christian and Granger, Eric and Dolz, Jose and Ayed, Ismail Ben},
  booktitle={International conference on medical imaging with deep learning},
  pages={285--296},
  year={2019},
  organization={PMLR}
}

@article{caliva2019distance,
  title={Distance map loss penalty term for semantic segmentation},
  author={Caliva, Francesco and Iriondo, Claudia and Martinez, Alejandro Morales and Majumdar, Sharmila and Pedoia, Valentina},
  journal={arXiv preprint arXiv:1908.03679},
  year={2019}
}

@inproceedings{choe2024open,
  title={Open-set domain adaptation for semantic segmentation},
  author={Choe, Seun-An and Shin, Ah-Hyung and Park, Keon-Hee and Choi, Jinwoo and Park, Gyeong-Moon},
  booktitle={Proceedings of the IEEE/CVF Conference on Computer Vision and Pattern Recognition},
  pages={23943--23953},
  year={2024}
}

@inproceedings{sun2023bdou,
  title={Boundary difference over union loss for medical image segmentation},
  author={Sun, Fan and Luo, Zhiming and Li, Shaozi},
  booktitle={International conference on medical image computing and computer-assisted intervention (MICCAI)},
  pages={292--301},
  year={2023},
  organization={Springer}
}

@inproceedings{rao2025spatial,
  title={Spatial Prior-Guided Boundary and Region-Aware 2D Lesion Segmentation in Neonatal Hypoxic Ischemic Encephalopathy},
  author={Rao, Amog and Shukla, Ananya and Bhargava, Jia and Ou, Yangming and Bao, Rina},
  booktitle={International Conference on Medical Image Computing and Computer-Assisted Intervention (MICCAI)},
  pages={520--530},
  year={2025},
  organization={Springer}
}

@article{yang2025unimatch,
  title={Unimatch v2: Pushing the limit of semi-supervised semantic segmentation},
  author={Yang, Lihe and Zhao, Zhen and Zhao, Hengshuang},
  journal={IEEE Transactions on Pattern Analysis and Machine Intelligence},
  volume={47},
  number={4},
  pages={3031--3048},
  year={2025},
  publisher={IEEE}
}

@inproceedings{shrivastava2016training,
  title={Training region-based object detectors with online hard example mining},
  author={Shrivastava, Abhinav and Gupta, Abhinav and Girshick, Ross},
  booktitle={Proceedings of the IEEE conference on computer vision and pattern recognition},
  pages={761--769},
  year={2016}
}

@article{song2025mcfnet,
  title={MCFNet: Multiscale Cross-Domain Fusion Network for {HSI} and {LiDAR} Data Joint Classification},
  author={Song, Qiya and Mo, Feng and Ding, Kexin and Xiao, Lin and Dian, Renwei and Kang, Xudong and Li, Shutao},
  journal={IEEE Transactions on Geoscience and Remote Sensing},
  volume={63},
  pages={1--12},
  year={2025},
  doi={10.1109/TGRS.2025.3567297}
}

@InProceedings{song2026robust,
    author    = {Song, Qiya and Xie, Yiqiang and Sun, Yuan and Dian, Renwei and Kang, Xudong},
    title     = {Robust Remote Sensing Image-Text Retrieval with Noisy Correspondence},
    booktitle = {Proceedings of the IEEE/CVF Conference on Computer Vision and Pattern Recognition (CVPR)},
    month     = {June},
    year      = {2026},
    pages     = {9732-9741}
}
}

\clearpage
\appendix
\appendix

\section*{Supplementary Material for Beyond Pixel-wise Supervision: Local Structure Regularization for Semantic Segmentation}

\section{Background on the Structure Tensor}
\label{app:structure_tensor_background}

The structure tensor is a classical tool for characterizing local geometric organization in images. Given a scalar image field $I$, its local gradients $I_x$ and $I_y$ describe first-order variations along the horizontal and vertical directions. The corresponding structure tensor is commonly defined as
\begin{equation}
\mathbf{J}(I)
=
\begin{bmatrix}
I_x^2 & I_x I_y \\
I_x I_y & I_y^2
\end{bmatrix},
\end{equation}
or as its locally averaged form within a neighborhood. This tensor summarizes the distribution of local gradient energy and provides a second-order description of local image structure. In particular, its anisotropy indicates whether a local region contains a dominant transition pattern, while its principal orientation reflects the dominant geometric direction of that transition.

In semantic segmentation, however, the quantity of interest is no longer a scalar intensity field, but a semantic field defined over multiple classes. Both the model prediction and the target label can be represented in this form: the prediction is a probability map, while the target is converted into a smoothed one-hot map. Therefore, to make structure-tensor analysis applicable to semantic segmentation, we extend it from a scalar image field $I$ to a generic multi-channel semantic field $\mathbf{U}\in\mathbb{R}^{K\times H\times W}$, where $\mathbf{U}$ can denote either the predicted probability map or the smoothed target map. For each class channel, spatial gradients are computed independently, and their gradient energies are then accumulated across classes:
\begin{equation}
J_{xx}(\mathbf{U})=\sum_{k=0}^{K-1} U_{x,k}^{2},\quad
J_{yy}(\mathbf{U})=\sum_{k=0}^{K-1} U_{y,k}^{2},\quad
J_{xy}(\mathbf{U})=\sum_{k=0}^{K-1} U_{x,k}U_{y,k}.
\end{equation}
This class-aware formulation allows the tensor to capture semantic transition structures rather than raw intensity variations. Based on these tensor components, the proposed LS regularization derives two complementary cues: Local Structure Magnitude (LSM), which measures the strength of local anisotropic semantic transitions, and Local Structure Orientation (LSO), which describes their dominant geometric orientation. By matching LSM and LSO between prediction and target fields within boundary-buffer regions, LS provides end-to-end supervision for local boundary-structure learning in deep segmentation models. Therefore, LS can be viewed as an adaptation of classical structure-tensor analysis from scalar image geometry to multi-channel semantic probability fields, making it suitable for differentiable boundary-structure regularization in deep segmentation models.

\begin{revision}
\section{Mathematical Interpretation and Scope of LS}
\label{app:interpretation}
For a symmetric positive-semidefinite tensor $\mathbf J=\left[\begin{smallmatrix}a&b\\b&c\end{smallmatrix}\right]$, the characteristic equation yields
\begin{equation}
\mu_{1,2}=\frac{a+c\pm\sqrt{(a-c)^2+4b^2}}{2}.
\end{equation}
Thus the unstabilized LSM equals the eigenvalue gap $\mu_1-\mu_2$, whereas the trace $a+c$ equals total gradient energy. A strong response indicates directional dominance. For a principal eigenvector axis at angle $\theta$, diagonalizing $\mathbf J$ gives
\begin{equation}
a-c=(\mu_1-\mu_2)\cos2\theta,\qquad 2b=(\mu_1-\mu_2)\sin2\theta.
\end{equation}
Dividing by the eigenvalue gap yields the double-angle descriptor. When both gaps are nonzero and numerical stabilization is negligible, the orientation penalty is
\begin{equation}
1-\langle\mathbf O_{\mathrm p},\mathbf O_{\mathrm y}\rangle
=1-\cos\bigl(2(\theta_{\mathrm p}-\theta_{\mathrm y})\bigr)
=2\sin^2(\theta_{\mathrm p}-\theta_{\mathrm y}).
\end{equation}
It is unchanged by reversing either axis by $\pi$. The principal gradient axis describes the transition normal, rather than the contour tangent.

When the eigenvalue gap vanishes, orientation is undefined. The stabilizer $\varepsilon$ avoids division by zero, so the descriptor need not have exactly unit norm near degenerate tensors. The angular identity above holds for nondegenerate tensors in the unstabilized limit. Target-magnitude weighting reduces the contribution of weak target structures, although smoothing, stabilization, and sample-wise normalization affect its numerical value. LS does not guarantee exact topology preservation or recovery of details absent from the target. Its interpretability concerns output-space geometry, rather than individual pretrained feature channels.

\end{revision}

\begin{revision}
\section{Training Computational Complexity of LS}
\label{app:training_complexity}

We evaluate the computational and practical overhead of LS using DINOv2-Base + UPerNet on ADE20K and Cityscapes. Table~\ref{tab:practical_overhead} summarizes the profiled FLOPs, measured training time, and GPU memory consumption. FLOPs are reported per input image, while training time is measured per epoch. All experiments are conducted on four A100 GPUs.

The additional LS computation consists of channel-wise smoothing, Sobel filtering, structure-tensor construction, and magnitude/orientation consistency evaluation. These operations scale linearly with the number of semantic classes and image pixels, with complexity $\mathcal{O}(KHW)$.

\begin{table}[ht]
\centering
\small
\setlength{\tabcolsep}{6pt}
\caption{Computational and practical overhead of LS under DINOv2-Base + UPerNet. FLOPs are profiled per image, while training time is measured per epoch on four A100 GPUs. Relative increases are reported for training time and GPU memory.}
\label{tab:practical_overhead}
\label{tab:ls_training_complexity}
\begin{tabular}{lrr}
\toprule
Measurement & ADE20K & Cityscapes \\
\midrule
Input size & $518\times518$ & $798\times798$ \\
Number of classes & 150 & 19 \\
\midrule
CE configuration (GFLOPs/image) & 155.44 & 480.80 \\
CE+LS configuration (GFLOPs/image) & 157.25 & 481.34 \\
\midrule
CE training time (s/epoch) & 260 & 100 \\
CE+LS training time (s/epoch) & 302 & 105 \\
Relative training-time increase & 16.15\% & 5.00\% \\
\midrule
CE GPU memory (MB) & 24,826 & 42,334 \\
CE+LS GPU memory (MB) & 30,104 & 42,494 \\
Relative GPU-memory increase & 21.26\% & 0.38\% \\
\midrule
Additional inference cost & 0 & 0 \\
\bottomrule
\end{tabular}
\end{table}

As shown in Table~\ref{tab:practical_overhead}, LS increases training time by 16.15\% on ADE20K and 5.00\% on Cityscapes, with corresponding GPU-memory increases of 21.26\% and 0.38\%. ADE20K incurs greater overhead despite its smaller input size because its 150 semantic channels require more probability-field operations and intermediate storage than the 19 channels of Cityscapes. FLOPs and practical training costs capture different aspects of computation: memory access and GPU-kernel execution costs are not fully reflected in FLOP counts. LS introduces no trainable parameters and is discarded during inference, leaving the deployed architecture and inference procedure unchanged.

\end{revision}

\section{Sensitivity Analysis of $\lambda_{\mathrm{ls}}$}
\label{app:hyperparameter_experiments}

The coefficient $\lambda_{\mathrm{ls}}$ controls the strength of the proposed LS regularization. To examine its effect, we evaluate $\lambda_{\mathrm{ls}}\in\{0.03,0.1,0.3,1.0\}$ under the DINOv2-Base + UPerNet setting on all four datasets, while keeping all other training settings unchanged. Both mIoU and Boundary mIoU (B-mIoU) are reported.

\begin{figure*}[h]
    \centering
    \begin{subfigure}[t]{0.48\textwidth}
        \centering
        \includegraphics[width=\linewidth]{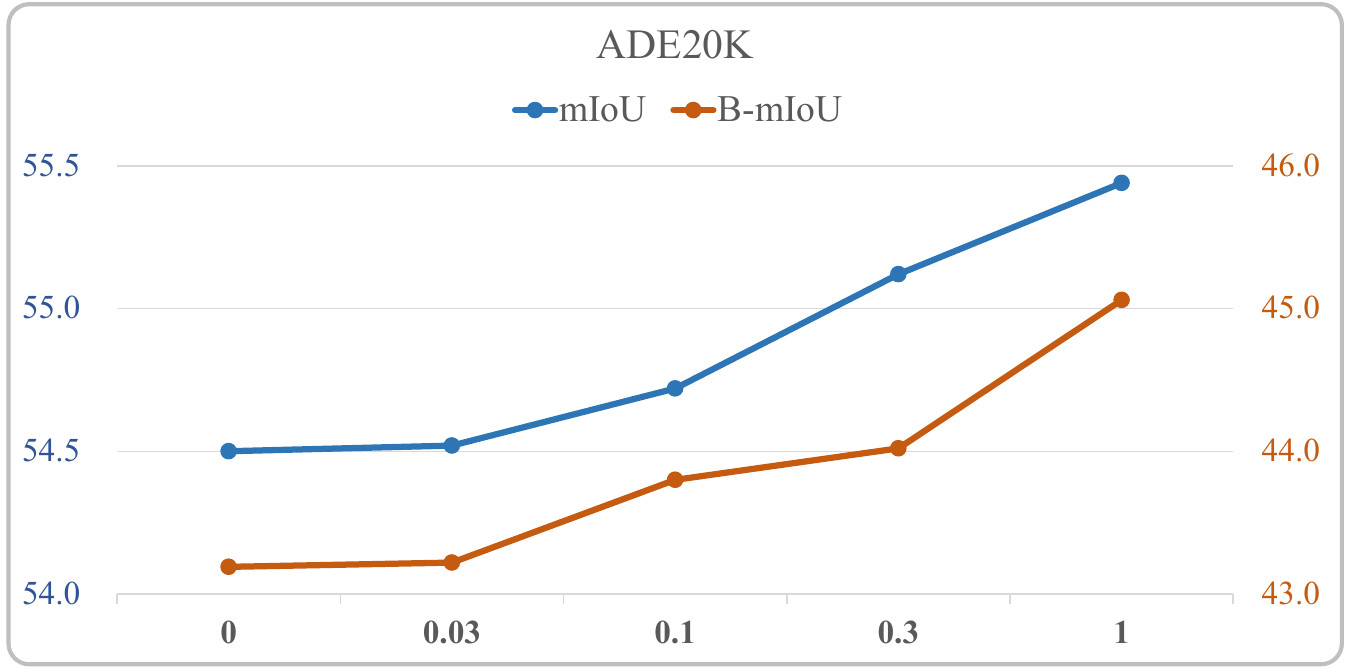}
        \caption{ADE20K}
        \label{fig:lambda_ls_ade20k}
    \end{subfigure}
    \hfill
    \begin{subfigure}[t]{0.48\textwidth}
        \centering
        \includegraphics[width=\linewidth]{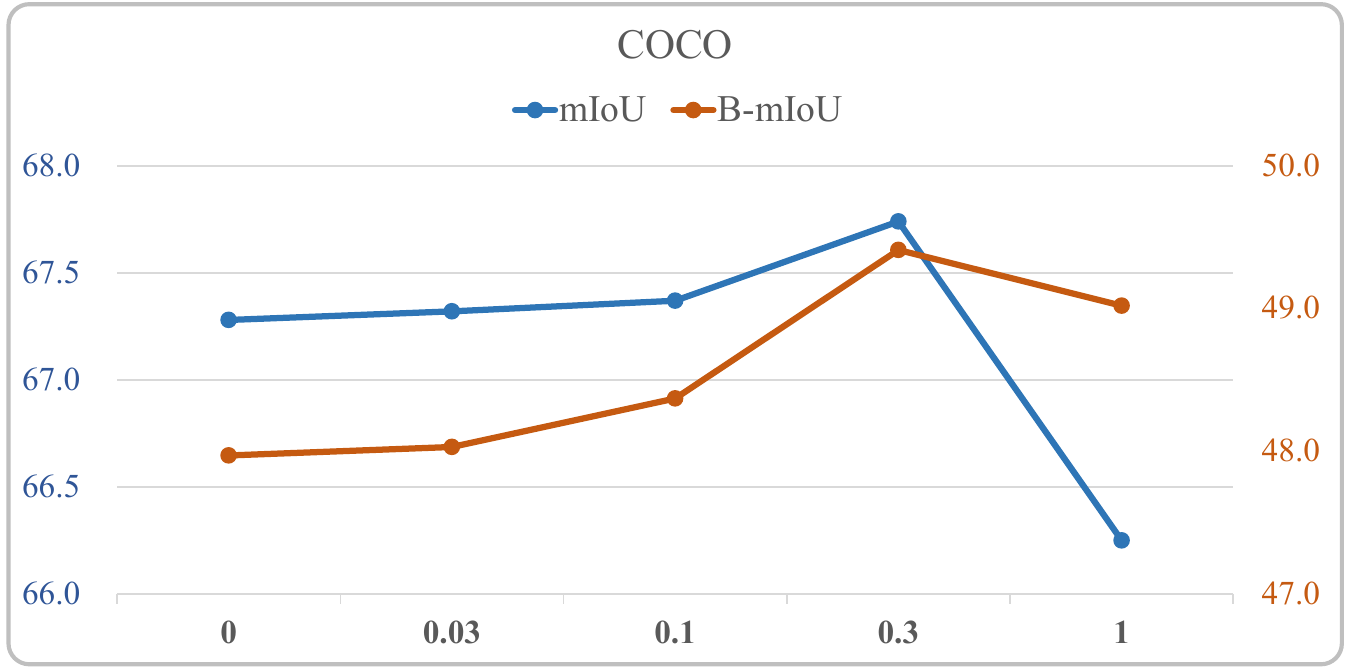}
        \caption{COCO}
        \label{fig:lambda_ls_coco}
    \end{subfigure}

    \begin{subfigure}[t]{0.48\textwidth}
        \centering
        \includegraphics[width=\linewidth]{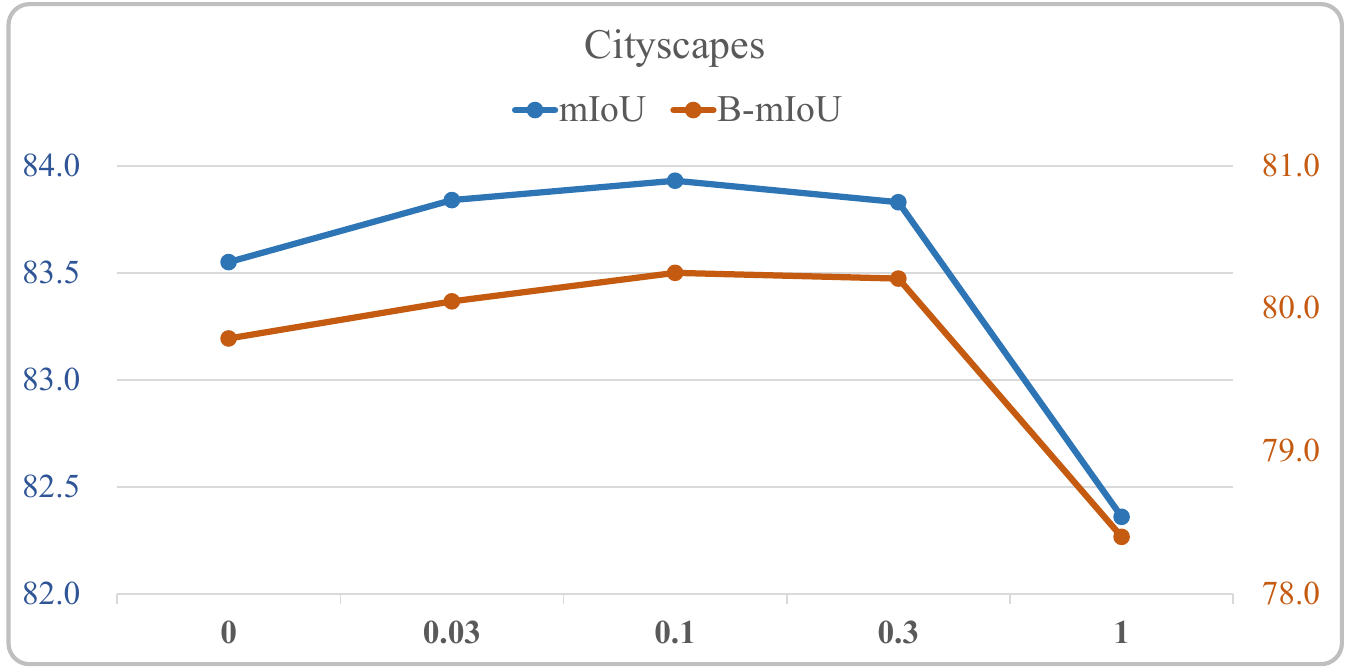}
        \caption{Cityscapes}
        \label{fig:lambda_ls_cityscapes}
    \end{subfigure}
    \hfill
    \begin{subfigure}[t]{0.48\textwidth}
        \centering
        \includegraphics[width=\linewidth]{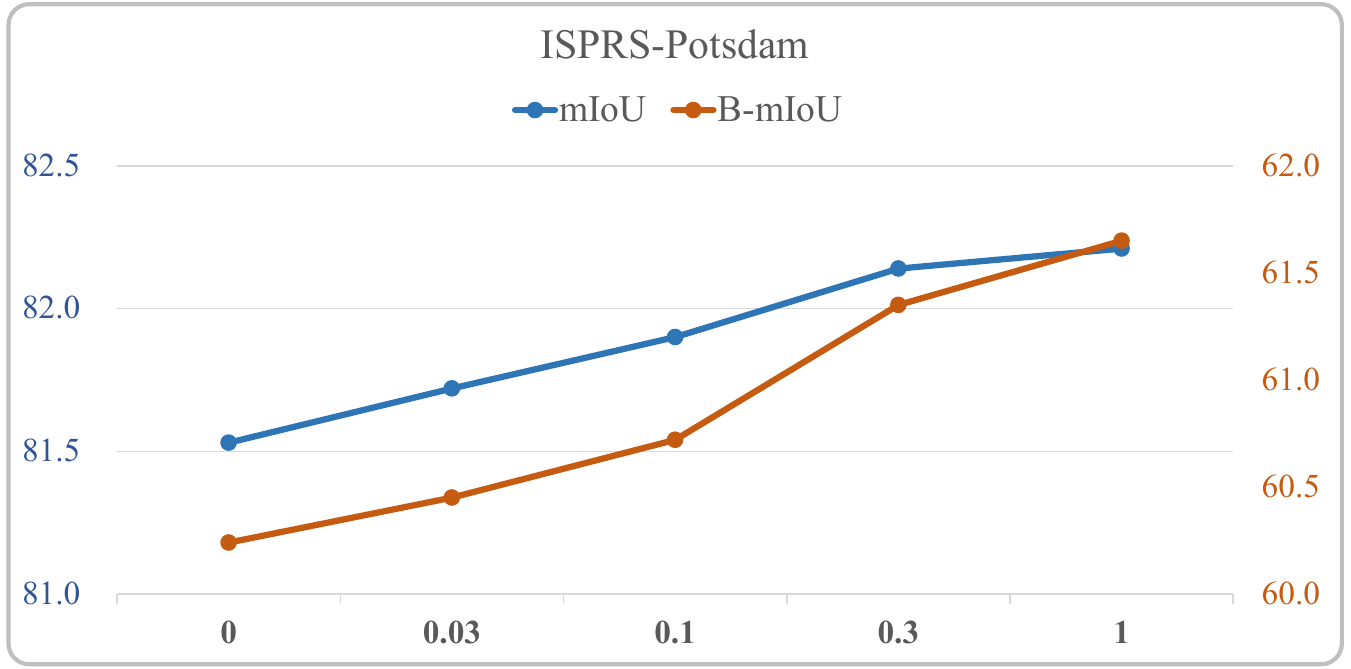}
        \caption{ISPRS-Potsdam}
        \label{fig:lambda_ls_isprs}
    \end{subfigure}

    \caption{Sensitivity curves of the LS loss weight $\lambda_{\mathrm{ls}}$ under the DINOv2-Base + UPerNet setting. The results show that LS improves boundary-sensitive performance across a broad range of $\lambda_{\mathrm{ls}}$ values, while overly large weights may over-constrain the prediction on some datasets.}
    \label{fig:lambda_ls_sensitivity_curves}
\end{figure*}

As shown in Table~\ref{tab:lambda_ls_sensitivity} and Fig.~\ref{fig:lambda_ls_sensitivity_curves}, LS is effective across a reasonably broad range of loss weights. For small to moderate values, i.e., $\lambda_{\mathrm{ls}}\in\{0.03,0.1,0.3\}$, it consistently improves both mIoU and B-mIoU over the CE baseline on all datasets, indicating that local structure supervision provides a stable auxiliary training signal. The optimal value varies across datasets, with $\lambda_{\mathrm{ls}}=1.0$ performing best on ADE20K and ISPRS-Potsdam, $\lambda_{\mathrm{ls}}=0.3$ on COCO, and $\lambda_{\mathrm{ls}}=0.1$ on Cityscapes.

\begin{table*}[h]
\centering
\small
\setlength{\tabcolsep}{3pt}
\renewcommand{\arraystretch}{1.05}
\caption{Sensitivity analysis of the LS loss weight $\lambda_{\mathrm{ls}}$ under the DINOv2-Base + UPerNet setting. CE denotes the baseline without LS regularization. Values in parentheses indicate the improvement over the CE baseline. Best results under each metric are in bold.}
\label{tab:lambda_ls_sensitivity}
\resizebox{\textwidth}{!}{
\begin{tabular}{l|ll|ll|ll|ll}
\toprule
\multirow{2}{*}{Loss Setting}
& \multicolumn{2}{c|}{\shortstack[c]{ADE20K\\[-1pt]\scriptsize DINOv2-B + UPerNet}}
& \multicolumn{2}{c|}{\shortstack[c]{COCO\\[-1pt]\scriptsize DINOv2-B + UPerNet}}
& \multicolumn{2}{c|}{\shortstack[c]{Cityscapes\\[-1pt]\scriptsize DINOv2-B + UPerNet}}
& \multicolumn{2}{c}{\shortstack[c]{ISPRS-Potsdam\\[-1pt]\scriptsize DINOv2-B + UPerNet}} \\
\cmidrule(lr){2-3}
\cmidrule(lr){4-5}
\cmidrule(lr){6-7}
\cmidrule(lr){8-9}
& mIoU & B-mIoU
& mIoU & B-mIoU
& mIoU & B-mIoU
& mIoU & B-mIoU \\
\midrule

CE
& 54.50 & 43.19
& 67.28 & 47.97
& 83.55 & 79.79
& 81.53 & 60.24 \\
\midrule

CE+LS, $\lambda_{\mathrm{ls}}=0.03$
& 54.52 \ogain{+0.02} & 43.22 \ogain{+0.03}
& 67.32 \ogain{+0.04} & 48.03 \ogain{+0.06}
& 83.84 \ogain{+0.29} & 80.05 \ogain{+0.26}
& 81.72 \ogain{+0.19} & 60.45 \ogain{+0.21} \\

CE+LS, $\lambda_{\mathrm{ls}}=0.1$
& 54.72 \ogain{+0.22} & 43.80 \ogain{+0.61}
& 67.37 \ogain{+0.09} & 48.37 \ogain{+0.40}
& \textbf{83.93} \ogain{+0.38} & \textbf{80.25} \ogain{+0.46}
& 81.90 \ogain{+0.37} & 60.72 \ogain{+0.48} \\

CE+LS, $\lambda_{\mathrm{ls}}=0.3$
& 55.12 \ogain{+0.62} & 44.02 \ogain{+0.83}
& \textbf{67.74} \ogain{+0.46} & \textbf{49.41} \ogain{+1.44}
& 83.83 \ogain{+0.28} & 80.21 \ogain{+0.42}
& 82.14 \ogain{+0.61} & 61.35 \ogain{+1.11} \\

CE+LS, $\lambda_{\mathrm{ls}}=1.0$
& \textbf{55.44} \ogain{+0.94} & \textbf{45.06} \ogain{+1.87}
& 66.25 \ggain{-1.03} & 49.02 \ogain{+1.05}
& 82.36 \ggain{-1.19} & 78.40 \ggain{-1.39}
& \textbf{82.21} \ogain{+0.68} & \textbf{61.65} \ogain{+1.41} \\
\bottomrule
\end{tabular}
}
\end{table*}

When $\lambda_{\mathrm{ls}}$ is too large, LS may become over-constraining. For example, $\lambda_{\mathrm{ls}}=1.0$ improves B-mIoU on COCO but decreases mIoU, and degrades both metrics on Cityscapes. Therefore, LS should be balanced with the primary CE supervision. In practice, moderate values such as $0.1$ and $0.3$ provide stable improvements, and the final $\lambda_{\mathrm{ls}}$ is selected on the validation set for each setting.

\section{Multi-seed Results}
\label{app:multi_seed}

Considering the substantial computational cost of training VFM-based segmentation models across multiple datasets, backbones, and decoders, the main experiments are conducted under a single but identical random seed for all compared methods. Since each comparison uses the same training protocol, data split, model setting, and random seed, the results remain relatively fair for evaluating the relative effect of different loss functions across datasets and model configurations.

To further examine the stability of the proposed LS regularization beyond a single-seed comparison, we additionally conduct three-seed experiments under representative DINOv2-based settings. Specifically, we evaluate DINOv2-Small/Base with UPerNet on ADE20K and ISPRS-Potsdam, covering both generic scene parsing and high-resolution remote sensing segmentation.

\begin{revision}
As shown in Table~\ref{tab:dinov2_mean_std}, CE+LS consistently outperforms the CE baseline across all tested settings in terms of both mIoU and B-mIoU. The improvements are particularly clear on the boundary-sensitive B-mIoU metric, while the standard deviations remain small across three seeds. These repeated runs support the consistency of gains in the tested settings; they do not establish statistical significance across all model configurations.

\end{revision}

\newcommand{\mstd}[2]{#1{\scriptsize\,\(\pm\)\,#2}}
\newcommand{\bmstd}[2]{\textbf{#1}{\scriptsize\,\(\pm\)\,#2}}

\begin{table*}[t]
\centering
\caption{Mean and standard deviation over three random seeds under DINOv2-based settings.}
\label{tab:dinov2_mean_std}
\resizebox{\textwidth}{!}{
\begin{tabular}{lllcccc}
\toprule
Backbone & Setting & Loss
& mIoU 
& B-mIoU 
& \(\Delta\) mIoU
& \(\Delta\) B-mIoU \\
\midrule
\multirow{8}{*}{DINOv2}
& \multirow{2}{*}{ADE20K/Small-UPerNet}
& CE
& \mstd{49.37}{0.19}
& \mstd{38.27}{0.20}
& -- & -- \\
& & CE+LS (\(\lambda_{ls}=1.0\))
& \bmstd{49.99}{0.08}
& \bmstd{39.89}{0.27}
& \textbf{+0.62} & \textbf{+1.62} \\

\cmidrule(lr){2-7}
& \multirow{2}{*}{ADE20K/Base-UPerNet}
& CE
& \mstd{54.33}{0.25}
& \mstd{43.08}{0.16}
& -- & -- \\
& & CE+LS (\(\lambda_{ls}=1.0\))
& \bmstd{55.36}{0.12}
& \bmstd{45.10}{0.06}
& \textbf{+1.03} & \textbf{+2.02} \\

\cmidrule(lr){2-7}
& \multirow{2}{*}{ISPRS-Potsdam/Small-UPerNet}
& CE
& \mstd{81.06}{0.05}
& \mstd{59.08}{0.07}
& -- & -- \\
& & CE+LS (\(\lambda_{ls}=1.0\))
& \bmstd{81.75}{0.03}
& \bmstd{60.55}{0.18}
& \textbf{+0.70} & \textbf{+1.47} \\

\cmidrule(lr){2-7}
& \multirow{2}{*}{ISPRS-Potsdam/Base-UPerNet}
& CE
& \mstd{81.46}{0.10}
& \mstd{60.15}{0.13}
& -- & -- \\
& & CE+LS (\(\lambda_{ls}=1.0\))
& \bmstd{82.19}{0.12}
& \bmstd{61.54}{0.18}
& \textbf{+0.73} & \textbf{+1.39} \\
\bottomrule
\end{tabular}
}
\end{table*}

\section{Compatibility with Region-Level Losses}
\label{app:region_level_results}

Although the proposed LS regularization directly improves the CE baseline, an important question is whether it is complementary to existing region-level losses. To answer this question, we further combine LS with Dice and Lov{\'a}sz \citep{Berman2018Lovasz} losses on top of the CE baseline. Here, CE serves as the baseline pixel-wise supervision, while Dice and Lov{\'a}sz are representative region-level losses that encourage region overlap and IoU-oriented optimization, respectively. In contrast, LS focuses on boundary-aware local structural consistency by explicitly regularizing the magnitude and orientation of local structures around object boundaries. Therefore, this experiment evaluates whether LS can provide additional structural supervision beyond existing region-level objectives.

\begin{table*}[h]
\centering
\small
\setlength{\tabcolsep}{3pt}
\renewcommand{\arraystretch}{1.05}
\caption{Compatibility of the proposed LS with representative region-level losses built upon the CE baseline. CE serves as the baseline pixel-wise loss, while Dice and Lov{\'a}sz are used as region-level losses. For each dataset, we use the backbone--decoder combination corresponding to the best baseline result in Tables~\ref{tab:backbone_comparison} and \ref{tab:decoder_comparison}. Values in parentheses indicate the improvement over the CE baseline. Best results are in bold.}
\label{tab:loss_comparison}
\resizebox{\textwidth}{!}{
\begin{tabular}{l|ll|ll|ll|ll}
\toprule
\multirow{2}{*}{Loss Setting}
& \multicolumn{2}{c|}{\shortstack[c]{ADE20K\\[-1pt]\scriptsize DINOv2-B + UPerNet}}
& \multicolumn{2}{c|}{\shortstack[c]{COCO\\[-1pt]\scriptsize DINOv2-B + UPerNet}}
& \multicolumn{2}{c|}{\shortstack[c]{Cityscapes\\[-1pt]\scriptsize DINOv2-B + DPT}}
& \multicolumn{2}{c}{\shortstack[c]{ISPRS-Potsdam\\[-1pt]\scriptsize DINOv2-B + DPT}} \\

\cmidrule(lr){2-3}\cmidrule(lr){4-5}\cmidrule(lr){6-7}\cmidrule(lr){8-9}
& mIoU & B-mIoU & mIoU & B-mIoU & mIoU & B-mIoU & mIoU & B-mIoU \\
\midrule

CE
& 54.50 & 43.19
& 67.28 & 47.97
& 84.82 & 81.24
& 81.71 & 60.76 \\
\midrule

\rowcolor{oursrow}
+LS (ours)
& 55.44 \ogain{+0.94} & 45.06 \ogain{+1.87}
& 67.74 \ogain{+0.46} & 49.41 \ogain{+1.44}
& 85.11 \ogain{+0.29} & 81.64 \ogain{+0.40}
& 82.13 \ogain{+0.42} & 61.85 \ogain{+1.09} \\
\midrule

+Dice
& 55.25 \bgain{+0.75} & 44.89 \bgain{+1.70}
& 67.61 \bgain{+0.33} & 49.21 \bgain{+1.24}
& 84.86 \bgain{+0.04} & 81.21 \bgain{-0.03}
& 82.24 \bgain{+0.53} & 61.39 \bgain{+0.63} \\

\rowcolor{oursrow}
+Dice+LS (ours)
& \textbf{56.08} \ogain{+1.58} & \textbf{46.05} \ogain{+2.86}
& \textbf{68.09} \ogain{+0.81} & 49.82 \ogain{+1.85}
& 85.15 \ogain{+0.33} & 81.69 \ogain{+0.45}
& \textbf{82.43} \ogain{+0.72} & \textbf{62.22} \ogain{+1.46} \\
\midrule

+Lov{\'a}sz \citep{Berman2018Lovasz}
& 55.57 \bgain{+1.07} & 45.14 \bgain{+1.95}
& 67.55 \bgain{+0.27} & 49.23 \bgain{+1.26}
& 85.21 \bgain{+0.39} & 81.71 \bgain{+0.47}
& 82.22 \bgain{+0.51} & 61.51 \bgain{+0.75} \\

\rowcolor{oursrow}
+Lov{\'a}sz+LS (ours)
& 55.75 \ogain{+1.25} & 45.94 \ogain{+2.75}
& 67.94 \ogain{+0.66} & \textbf{50.09} \ogain{+2.12}
& \textbf{85.29} \ogain{+0.47} & \textbf{81.85} \ogain{+0.61}
& 82.33 \ogain{+0.62} & 62.09 \ogain{+1.33} \\
\bottomrule

\end{tabular}
}
\end{table*}

The results are reported in Table~\ref{tab:loss_comparison}. First, adding LS to the CE baseline consistently improves both mIoU and B-mIoU across all datasets. The gains are especially clear on boundary-sensitive performance, with B-mIoU improvements of 1.87, 1.44, 0.40, and 1.09 points on ADE20K, COCO, Cityscapes, and ISPRS-Potsdam, respectively. This shows that local structural supervision provides useful information beyond the standard pixel-wise CE loss.

More importantly, LS remains effective when combined with region-level losses. Compared with CE+Dice, adding LS further improves B-mIoU by 1.16, 0.61, 0.48, and 0.83 points on ADE20K, COCO, Cityscapes, and ISPRS-Potsdam, respectively. Similarly, compared with CE+Lov{\'a}sz, adding LS brings additional B-mIoU gains of 0.80, 0.86, 0.14, and 0.58 points. These improvements demonstrate that LS is not simply duplicating the effect of Dice or Lov{\'a}sz. While Dice and Lov{\'a}sz mainly optimize region overlap or IoU-oriented objectives, LS explicitly constrains local boundary structures. Therefore, LS is complementary to existing region-level losses and can further enhance boundary-sensitive segmentation performance when integrated with them.

\begin{revision}

\begin{revision}
\section{Optimization Details and Frozen-Encoder Control}
\label{app:training_details}
The main VFM experiments jointly optimize the backbone and decoder, using AdamW with $\beta=(0.9,0.999)$, weight decay $0.01$, backbone learning rate $5\times10^{-6}$, decoder learning rate $2\times10^{-4}$, and polynomial decay with power $0.9$. Four A100 GPUs are used. Per-GPU batch sizes are 8 on ADE20K, COCO, and ISPRS-Potsdam and 4 on Cityscapes. CE and CE+LS share initialization, sampling, and optimization within each configuration. Table~\ref{tab:parameter_counts} lists trainable parameters; decoder counts vary with feature dimension and class count. LS introduces no learnable parameters.

\begin{table}[ht]
\centering\small
\caption{Trainable parameter counts in the main end-to-end settings.}
\label{tab:parameter_counts}
\begin{tabular}{llr}
\toprule
Component&Configuration&Trainable parameters\\
\midrule
Backbone&DINOv2-S&22.1M\\
Backbone&DINOv2-B&86.6M\\
Backbone&DINOv3-S&21.6M\\
Backbone&DINOv3-B&85.7M\\
Backbone&RADIOv2.5-B&98.2M\\
\midrule
Decoder&Linear&0.002--0.115M\\
Decoder&UPerNet&2.02--2.73M\\
Decoder&DPT&2.74--10.96M\\
\bottomrule
\end{tabular}
\end{table}

\paragraph{Frozen-encoder control.}
On ISPRS-Potsdam, all 86.6M DINOv2-B parameters are frozen and the encoder remains in evaluation mode. Only the 2.71M UPerNet parameters are optimized, with learning rate $2\times10^{-4}$. Frozen CE and CE+LS share their training settings; LS uses $\lambda_{\mathrm{ls}}=1.0$. Table~\ref{tab:frozen_control} shows gains of 0.73 mIoU and 1.52 B-mIoU with the frozen encoder, compared with 0.68 and 1.41 under end-to-end optimization. LS improves segmentation accuracy in both training regimes, while end-to-end fine-tuning achieves higher absolute accuracy.

\begin{table}[ht]
\centering\small
\caption{Frozen-encoder control: DINOv2-B + UPerNet on ISPRS-Potsdam.}
\label{tab:frozen_control}
\begin{tabular}{llrrr}
\toprule
Encoder&Objective&Trainable parameters&mIoU&B-mIoU\\
\midrule
Fine-tuned&CE&89.3M&81.53&60.24\\
Fine-tuned&CE+LS&89.3M&82.21&61.65\\
Frozen&CE&2.71M&79.50&56.21\\
Frozen&CE+LS&2.71M&80.23&57.73\\
\bottomrule
\end{tabular}
\end{table}

\section{Native Segmentation Models and Stronger Decoders}
\label{app:native_models}
We evaluate SegFormer-B5~\citep{Xie2021SegFormer} and Swin-B + Mask2Former~\citep{Cheng2022Mask2Former}, alongside DINOv2-B + UPerNet. All are fine-tuned end-to-end, with the same general AdamW/poly-decay strategy, data-processing and evaluation protocols, and best-checkpoint selection by validation mIoU. Within each model, CE and CE+LS share initialization and optimization; only the objective changes. Trainable parameter counts are approximately 84.7M, 106.9M, and 89.3M, respectively.

Swin-B supplies hierarchical multi-scale features directly to Mask2Former; a plain DINOv2 ViT would require an additional adapter. This experiment therefore tests the complete native Swin-B + Mask2Former architecture rather than isolating a decoder replacement under an identical backbone. LS is applied without architectural modifications.

\begin{table}[ht]
\centering\small
\caption{Native-model comparison. All reported metrics are percentages.}
\label{tab:native_models}
\setlength{\tabcolsep}{4pt}
\begin{tabular}{llrrrr}
\toprule
&&\multicolumn{2}{c}{CE}&\multicolumn{2}{c}{CE+LS}\\
Dataset&Model&mIoU&B-mIoU&mIoU&B-mIoU\\
\midrule
ADE20K&DINOv2-B + UPerNet&54.50&43.19&55.44&45.06\\
&Swin-B + Mask2Former&51.95&43.55&53.57&45.32\\
&SegFormer-B5&49.67&40.09&50.17&41.83\\
\midrule
ISPRS-Potsdam&DINOv2-B + UPerNet&81.53&60.24&82.21&61.65\\
&Swin-B + Mask2Former&80.81&59.36&81.40&60.60\\
&SegFormer-B5&77.40&53.65&78.06&55.52\\
\bottomrule
\end{tabular}
\end{table}

On ADE20K, LS improves Mask2Former by 1.62 mIoU/1.77 B-mIoU and SegFormer by 0.50/1.74 points; on ISPRS-Potsdam the gains are 0.59/1.24 and 0.66/1.87. DINOv2-B + UPerNet with LS obtains the highest mIoU on both datasets and the highest B-mIoU on ISPRS-Potsdam, while Mask2Former with LS has slightly higher ADE20K B-mIoU (45.32 versus 45.06). The consistent gains demonstrate that LS is compatible with both VFM-based and native segmentation architectures under the evaluated training protocol.

\section{Sensitivity to Boundary-Buffer Size}
\label{app:buffer_sensitivity}
The default boundary-buffer kernel is $k_b=3$ for all datasets and model configurations; it is not tuned separately. Using DINOv2-B + UPerNet, we evaluate $k_b\in\{3,5,7\}$ on ADE20K and ISPRS-Potsdam with $\lambda_{\mathrm{ls}}=1.0$, holding splits, batch sizes, GPU counts, and optimization schedules fixed. The results are presented in Table~\ref{tab:buffer_sensitivity}.

\begin{table}[ht]
\centering\small
\caption{Boundary-buffer sensitivity on ADE20K and ISPRS-Potsdam.}
\label{tab:buffer_sensitivity}
\begin{tabular}{llrr}
\toprule
Dataset & Objective / $k_b$ & mIoU & B-mIoU \\
\midrule
ADE20K & CE & 54.50 & 43.19 \\
& CE+LS / 3 (default) & 55.44 & 45.06 \\
& CE+LS / 5 & 55.30 & 45.15 \\
& CE+LS / 7 & 55.07 & 44.91 \\
\midrule
ISPRS-Potsdam & CE & 81.53 & 60.24 \\
& CE+LS / 3 (default) & 82.21 & 61.65 \\
& CE+LS / 5 & 82.19 & 61.58 \\
& CE+LS / 7 & 82.30 & 61.59 \\
\bottomrule
\end{tabular}
\end{table}

All evaluated kernel sizes improve both mIoU and B-mIoU over CE on both datasets. On ISPRS-Potsdam, mIoU spans 82.19--82.30 and B-mIoU spans 61.58--61.65, corresponding to ranges of 0.11 and 0.07 percentage points. On ADE20K, B-mIoU gains range from 1.72 to 1.96 points, with $k_b=3$ achieving the highest mIoU. These results indicate that LS remains effective across the evaluated buffer sizes. We retain the compact $k_b=3$ globally to provide localized boundary supervision. The loss weight is the only dataset-selected LS hyperparameter; its sensitivity is analyzed in Appendix~\ref{app:hyperparameter_experiments}.

\section{Cross-Class Aggregation, Target Smoothing, and Locality}
\label{app:design_clarifications}
\paragraph{Cross-class aggregation.}
Across a semantic transition, one class probability typically decreases as another increases. Summing gradient outer products captures their shared geometric transition while removing dependence on class order and gradient sign. The descriptor intentionally discards explicit class-pair identity: two differently labeled but geometrically similar boundaries may have similar LS descriptors. CE remains necessary to supervise semantic categories. At multi-class junctions, the aggregate tensor describes a dominant transition, rather than each pair independently. This class-agnostic geometry avoids dataset-specific transition graphs and uses $\mathcal O(KHW)$ operations; explicitly modeling every pair can require $\mathcal O(K^2HW)$ computation and larger intermediate memory. Class-pair-aware or channel-weighted variants remain possible extensions.

\paragraph{Target-field smoothing.}
One-hot annotations have abrupt transitions and rasterization artifacts. A $3\times3$ mean filter makes the auxiliary target field continuous and more stable. Predictions are already continuous softmax probabilities; further smoothing could attenuate weak transitions that LS should expose. CE still uses the original labels, including thin structures. The symmetric filter smooths around the annotated contour, while fixed-scale averaging may attenuate very thin structures or fine corners. The original labels continue to provide precise pixel-wise CE supervision.

\paragraph{Local support of the structure tensor.}
Classical tensors often apply an additional spatial average to $J_{xx},J_{yy},J_{xy}$. Here each class gradient already uses a $3\times3$ Sobel neighborhood, and no additional averaging of gradient products is used. The objective is localized boundary supervision; a larger averaging region may mix nearby contours, corners, and multi-class junctions. Annotation noise is handled by target smoothing. The formulation therefore uses the Sobel neighborhood for local geometry estimation and target smoothing for annotation regularization.

\paragraph{Reading the orientation maps.}
For a vertical contour, probabilities vary mainly horizontally, so $J_{xx}$ dominates $J_{yy}$ and the principal transition axis is horizontal. Orientation colors encode an axis angle over $[0,\pi)$: similar colors indicate aligned local transitions; opposite signed gradients represent the same boundary axis. The magnitude map highlights dominant anisotropic transitions, rather than assigning semantic identities.

\paragraph{Beyond independent pixel classification.}
LS remains a dense loss represented by spatial maps, but every descriptor depends on neighboring probabilities and jointly aggregates class-wise gradient statistics. It augments CE with neighborhood geometry rather than abandoning pixel-indexed optimization. A localized contour can still have a weak probability transition or inconsistent neighboring transition directions. Magnitude and orientation consistency target these two failure modes. Explicit topology preservation is not guaranteed.

\section{Direct Sobel-Gradient Matching Control}
\label{app:sobel_control}
A direct Sobel baseline uses the same target smoothing, Sobel filters, and boundary-buffer support as LS, but matches class-wise horizontal and vertical gradients directly. LS instead forms their joint tensor statistics and matches magnitude and orientation. All methods share data splits, pretrained initialization, batch sizes, epochs, optimizer, and learning-rate schedule under DINOv2-B + UPerNet.

\begin{table}[ht]
\centering\small
\caption{Direct Sobel matching versus LS under the same backbone and decoder.}
\label{tab:sobel_control}
\begin{tabular}{llrr}
\toprule
Dataset&Objective&mIoU&B-mIoU\\
\midrule
ADE20K&CE&54.50&43.19\\
&CE+Sobel&54.61&43.55\\
&CE+LS&55.44&45.06\\
\midrule
ISPRS-Potsdam&CE&81.53&60.24\\
&CE+Sobel&81.83&60.83\\
&CE+LS&82.21&61.65\\
\bottomrule
\end{tabular}
\end{table}

Direct gradient matching improves both baselines, but LS exceeds it by 0.83 mIoU/1.51 B-mIoU on ADE20K and 0.38/0.82 on ISPRS-Potsdam. These results support a benefit beyond adding Sobel supervision alone in the tested settings.

\paragraph{Comparison with other boundary objectives.}
The main comparison adds each objective to CE, tunes loss weights on validation data, and fixes the training protocol within each dataset/model. Different losses target contour distance, overlap, topology, or morphology and need not provide equally effective gradients for these probability-field configurations. Sparse or perturbation-sensitive boundary supervision and competing optimization signals are possible explanations for degradation, rather than directly measured causes. LS acts on soft probabilities through differentiable local operations. The comparison characterizes the effectiveness of these objectives under the same segmentation and validation-based tuning protocol.

\section{Probability-Field Evaluation Details}
\label{app:field_analysis}

We conduct a component-wise probability-field analysis on ADE20K and ISPRS-Potsdam using DINOv2-Base + UPerNet. LSM Field and LSO Field are computed using the magnitude and orientation discrepancy measures defined in Eqs.~\ref{eq:lsm_loss} and~\ref{eq:lso_loss}, respectively. Lower values indicate better agreement between predicted and target structures. SDF Match evaluates boundary alignment using signed distance fields, with higher values indicating better agreement between predicted and ground-truth boundaries. For the two field metrics, the one-hot ground truth is smoothed using a $3\times3$ mean filter. All methods use the same ground-truth-defined boundary support to ensure a consistent comparison.

\begin{table}[ht]
\centering
\small
\setlength{\tabcolsep}{5pt}
\caption{Component-wise probability-field analysis using DINOv2-Base + UPerNet. Lower LSM/LSO Field discrepancies and higher SDF Match indicate better agreement with the target.}
\label{tab:field_analysis}
\begin{tabular}{llrrr}
\toprule
Dataset & Objective & LSM Field $\downarrow$ & LSO Field $\downarrow$ & SDF Match $\uparrow$ \\
\midrule
ADE20K & CE & 0.6849 & 0.4853 & 0.6460 \\
& CE+LSM & 0.6293 & 0.4939 & 0.6668 \\
& CE+LSO & 0.6860 & 0.4148 & 0.6535 \\
& CE+LSM+LSO & 0.6363 & 0.4221 & 0.6684 \\
\midrule
ISPRS-Potsdam & CE & 0.7152 & 0.3212 & 0.6990 \\
& CE+LSM & 0.6689 & 0.3361 & 0.7066 \\
& CE+LSO & 0.7128 & 0.2930 & 0.7039 \\
& CE+LSM+LSO & 0.6513 & 0.2937 & 0.7158 \\
\bottomrule
\end{tabular}
\end{table}

As shown in Table~\ref{tab:field_analysis}, LSM and LSO exhibit distinct and complementary effects. Adding LSM alone reduces magnitude discrepancy from 0.6849 to 0.6293 on ADE20K and from 0.7152 to 0.6689 on ISPRS-Potsdam. Adding LSO alone reduces orientation discrepancy from 0.4853 to 0.4148 and from 0.3212 to 0.2930, respectively. These component-wise changes are consistent with the quantities directly regularized by the two terms.

Combining LSM and LSO achieves the highest SDF Match on both datasets, increasing it from 0.6460 to 0.6684 on ADE20K and from 0.6990 to 0.7158 on ISPRS-Potsdam. Although the combined objective does not minimize every individual discrepancy, it provides the best overall boundary alignment among the evaluated variants. These results support the complementary roles of LSM in regularizing transition strength and LSO in regularizing transition direction.

\end{revision}

\end{revision}

\clearpage
\section*{NeurIPS Paper Checklist}

\begin{enumerate}

\item {\bf Claims}
    \item[] Question: Do the main claims made in the abstract and introduction accurately reflect the paper's contributions and scope?
    \item[] Answer: \answerYes{}.
    \item[] Justification: The abstract and introduction clearly state that the paper proposes Local Structure (LS) regularization to enhance fine-grained detail delineation in semantic segmentation, which models semantic boundary neighborhoods using structure-tensor-based Local Structure Magnitude (LSM) and Local Structure Orientation (LSO). The claims are supported by experiments on four datasets, multiple VFM backbones, different decoders, and comparisons with representative boundary/topology-related losses.

\item {\bf Limitations}
    \item[] Question: Does the paper discuss the limitations of the work performed by the authors?
    \item[] Answer: \answerYes{}.
    \item[] Justification: The conclusion discusses a limitation of the current LS formulation, namely that it uses fixed structural scales and loss weights, while boundary patterns may vary across object sizes and scene layouts. The paper also points to adaptive LS estimation based on local boundary complexity or prediction uncertainty as future work.

\item {\bf Theory assumptions and proofs}
    \item[] Question: For each theoretical result, does the paper provide the full set of assumptions and a complete (and correct) proof?
    \item[] Answer: \answerNA{}.
    \item[] Justification: The paper does not present theoretical theorems or formal proofs. Rather, it models the proposed LS regularization by adapting and extending the classical theory of structure tensor. The mathematical formulations are used to define the proposed LS regularization, including boundary-buffer construction, structure-tensor-based LSM/LSO representations, and the final loss.

    \item {\bf Experimental result reproducibility}
    \item[] Question: Does the paper fully disclose all the information needed to reproduce the main experimental results of the paper to the extent that it affects the main claims and/or conclusions of the paper (regardless of whether the code and data are provided or not)?
    \item[] Answer: \answerYes{}.
    \item[] Justification: The paper describes the datasets, VFM backbones, decoders, evaluation metrics, loss formulations, and hyperparameter selection strategy used in the experiments. The submitted code further provides an avenue to reproduce the proposed LS regularization.

\item {\bf Open access to data and code}
    \item[] Question: Does the paper provide open access to the data and code, with sufficient instructions to faithfully reproduce the main experimental results, as described in supplemental material?
    \item[] Answer: \answerYes{}.
    \item[] Justification: The code has been uploaded as part of the submission material, and the experiments are conducted on publicly available datasets, including ADE20K, COCO, Cityscapes, and ISPRS-Potsdam. The paper cites the original dataset and model sources, and the submitted code provides the implementation of the proposed LS regularization.

\item {\bf Experimental setting/details}
    \item[] Question: Does the paper specify all the training and test details (e.g., data splits, hyperparameters, how they were chosen, type of optimizer) necessary to understand the results?
    \item[] Answer: \answerYes{}.
    \item[] Justification: The paper specifies the datasets, data splits, evaluated backbones and decoders, optimizer, evaluation metrics, and the search range used to select the LS loss weight. All methods are trained and evaluated under the same protocol with the same random seed (12345) to ensure fair comparison.
    
\item {\bf Experiment statistical significance}
    \item[] Question: Does the paper report error bars suitably and correctly defined or other appropriate information about the statistical significance of the experiments?
\begin{revision}
    \item[] Answer: \answerYes{}.
    \item[] Justification: Appendix~\ref{app:multi_seed} reports mean and standard deviation across three random seeds for DINOv2-Small/Base with UPerNet on ADE20K and ISPRS-Potsdam. These describe run-to-run variability, not confidence intervals or formal significance tests. Other main comparisons use the same single seed (12345).

\end{revision}

\item {\bf Experiments compute resources}
    \item[] Question: For each experiment, does the paper provide sufficient information on the computer resources (type of compute workers, memory, time of execution) needed to reproduce the experiments?
    \item[] Answer: \answerNo{}.
\begin{revision}
    \item[] Justification: Training uses four A100 GPUs. Appendix~\ref{app:training_complexity} reports per-epoch time and GPU memory for CE and CE+LS on ADE20K and Cityscapes, and Appendix~\ref{app:training_details} reports trainable parameters. Resource measurements are not available for every experimental configuration or for the total project, so this disclosure remains partial.

\end{revision}
    
\item {\bf Code of ethics}
    \item[] Question: Does the research conducted in the paper conform, in every respect, with the NeurIPS Code of Ethics \url{https://neurips.cc/public/EthicsGuidelines}?
    \item[] Answer: \answerYes{}.
    \item[] Justification: The research uses publicly available semantic segmentation datasets and existing pretrained visual foundation models, and does not involve private data, human subjects, or deceptive data collection. The study is conducted for improving general semantic segmentation methodology and conforms to the NeurIPS Code of Ethics.

\item {\bf Broader impacts}
    \item[] Question: Does the paper discuss both potential positive societal impacts and negative societal impacts of the work performed?
    \item[] Answer: \answerNo{}.
    \item[] Justification: The paper focuses on a general semantic segmentation training regularizer and does not include a dedicated broader-impact discussion. 
    
\item {\bf Safeguards}
    \item[] Question: Does the paper describe safeguards that have been put in place for responsible release of data or models that have a high risk for misuse (e.g., pre-trained language models, image generators, or scraped datasets)?
    \item[] Answer: \answerNA{}.
    \item[] Justification: The paper does not release high-risk pretrained generative models, language models, or scraped datasets. It proposes a training regularization loss for semantic segmentation and evaluates it on standard public benchmarks.

\item {\bf Licenses for existing assets}
    \item[] Question: Are the creators or original owners of assets (e.g., code, data, models), used in the paper, properly credited and are the license and terms of use explicitly mentioned and properly respected?
    \item[] Answer: \answerYes{}.
    \item[] Justification: The paper cites the original sources for all datasets, pretrained VFM backbones, decoders, and baseline losses used in the experiments. The datasets and pretrained models are used for academic research following their intended benchmark and research usage.

\item {\bf New assets}
    \item[] Question: Are new assets introduced in the paper well documented and is the documentation provided alongside the assets?
    \item[] Answer: \answerNA{}.
    \item[] Justification: The paper does not introduce a new dataset, benchmark, pretrained model, or other standalone asset. The main contribution is a training regularization method for semantic segmentation, whose implementation is included in the submitted code.

\item {\bf Crowdsourcing and research with human subjects}
    \item[] Question: For crowdsourcing experiments and research with human subjects, does the paper include the full text of instructions given to participants and screenshots, if applicable, as well as details about compensation (if any)? 
    \item[] Answer: \answerNA{}.
    \item[] Justification: The paper does not involve crowdsourcing experiments or research with human subjects.

\item {\bf Institutional review board (IRB) approvals or equivalent for research with human subjects}
    \item[] Question: Does the paper describe potential risks incurred by study participants, whether such risks were disclosed to the subjects, and whether Institutional Review Board (IRB) approvals (or an equivalent approval/review based on the requirements of your country or institution) were obtained?
    \item[] Answer: \answerNA{}.
    \item[] Justification: The paper does not involve human subjects, user studies, crowdsourcing, or collection of personal data, so IRB approval is not applicable.

\item {\bf Declaration of LLM usage}
    \item[] Question: Does the paper describe the usage of LLMs if it is an important, original, or non-standard component of the core methods in this research? Note that if the LLM is used only for writing, editing, or formatting purposes and does \emph{not} impact the core methodology, scientific rigor, or originality of the research, declaration is not required.
    \item[] Answer: \answerNA{}.
    \item[] Justification: The core method does not involve LLMs as an important, original, or non-standard component. LLMs were used only when necessary for language polishing, editing, or formatting, and their use did not affect the methodology, experiments, results, or scientific claims of the paper.

\end{enumerate}

\end{document}